\documentclass[letterpaper]{article} 
\usepackage{aaai2027}  
\usepackage[hyphens]{url}  
\usepackage{graphicx} 
\usepackage{amsmath}
\usepackage{natbib}  
\usepackage{caption} 
\usepackage{algorithm}
\usepackage{algorithmic}
\usepackage{threeparttable}
\usepackage{array}
\usepackage{enumitem}
\usepackage{natbib}
\usepackage{caption}
\usepackage{booktabs}
\usepackage{tabularx}
\usepackage{array}
\usepackage{graphicx}
\usepackage{fontawesome5}

\usepackage{newfloat}
\usepackage{listings}
\DeclareCaptionStyle{ruled}{labelfont=normalfont,labelsep=colon,strut=off} 
\floatstyle{ruled}
\newfloat{listing}{tb}{lst}{}
\floatname{listing}{Listing}

\usepackage{booktabs}

\usepackage{tcolorbox}
\tcbuselibrary{listings,breakable,skins}
\definecolor{promptframe}{RGB}{52,73,94}
\definecolor{promptback}{RGB}{246,248,250}
\newtcblisting{promptbox}[1]{%
  enhanced, breakable, listing only, title={#1},
  fonttitle=\bfseries\footnotesize, coltitle=white,
  colbacktitle=promptframe, colframe=promptframe, colback=promptback,
  boxrule=0.6pt, arc=1.2mm, left=1.5mm, right=1.5mm, top=1mm, bottom=1mm,
  toptitle=0.5mm, bottomtitle=0.5mm, before skip=6pt, after skip=8pt,
  listing options={basicstyle=\footnotesize\ttfamily, numbers=none, xleftmargin=0pt,
    columns=fullflexible, keepspaces=true, breaklines=true, breakatwhitespace=true,
    breakindent=1em, showstringspaces=false, upquote=true, aboveskip=0pt, belowskip=0pt}}

\title{MSK-CRAFT: Benchmarking Tool-Using Agents for Structured Musculoskeletal Radiograph Assessment}
\author {
    Songxiao Yang\textsuperscript{\rm 1}\equalcontrib,
    Pengyu Dai\textsuperscript{\rm 2,3}\equalcontrib,
    Haolin Wang\textsuperscript{\rm 4}\equalcontrib,
    Junmu Peng\textsuperscript{\rm 4}, Jian Song\textsuperscript{\rm 2},\\
    Hongruixuan Chen\textsuperscript{\rm 2},
    Shinya Takamaeda-Yamazaki\textsuperscript{\rm 2,3},
    Yafei Ou\textsuperscript{\rm 2}\footnote{Corresponding author: Yafei Ou (yafei.ou@riken.jp).}
}
\affiliations {
    \textsuperscript{\rm 1}Institute of Science Tokyo\\
    \textsuperscript{\rm 2}RIKEN\\
    \textsuperscript{\rm 3}University of Tokyo\\
    \textsuperscript{\rm 4}Hokkaido University\\
}

\begin{document}

\maketitle

\begin{abstract}
Plain radiography is widely used for musculoskeletal (MSK) assessment, including inflammatory joint-damage scoring, skeletal-maturity estimation, fracture characterization, and bone tumor evaluation. Unlike coarse abnormality recognition, these tasks require structured assessments that may combine localized findings, quantitative or ordinal estimates, multi-image comparison, and uncertainty-aware refusal. However, existing MSK imaging benchmarks mainly evaluate isolated prediction tasks, while current medical-agent benchmarks do not directly test whether agents can orchestrate imperfect image-analysis tools to produce standardized and auditable radiographic assessments. We introduce MSK-CRAFT, to our knowledge the first agent benchmark for structured MSK radiograph assessment using upper-extremity radiographs as a controlled MSK setting. MSK-CRAFT contains 18,351 question--answer pairs spanning five top-level tasks, 23 subtasks, and 27 raw question types, across five granularity levels (G0–G4), covering rheumatoid arthritis assessment using Sharp/van der Heijde (SvdH) scoring, bone-age assessment, fracture and bone tumor evaluation, and out-of-scope handling, with support for longitudinal and bilateral comparison. It provides 48 typed MCP-compatible tools with reliability information and a trace-grounded protocol for evaluating final accuracy, routing, tool use, calibration, refusal, and efficiency. Experiments on 574 expert-selected questions demonstrate the benefits of combining specialist perception with agent-mediated tool use, improving answer accuracy from 0.36 to 0.54 with the same Qwen3-VL backbone. Across ten tool-using agents, accuracy ranges from 0.47 to 0.58, with expected calibration error (ECE) values between 0.20 and 0.38. Further analysis identifies persistent limitations in evidence integration and case-level synthesis, even when agents have access to specialist tools.
  \\
  \small \textbf{\mbox{\faGithub\hspace{.25em} Benchmark \& Code:}} github.com/YSongxiao/\\MSK-CRAFT\\
  \raisebox{-0.3\height}{\includegraphics[width=0.35cm]{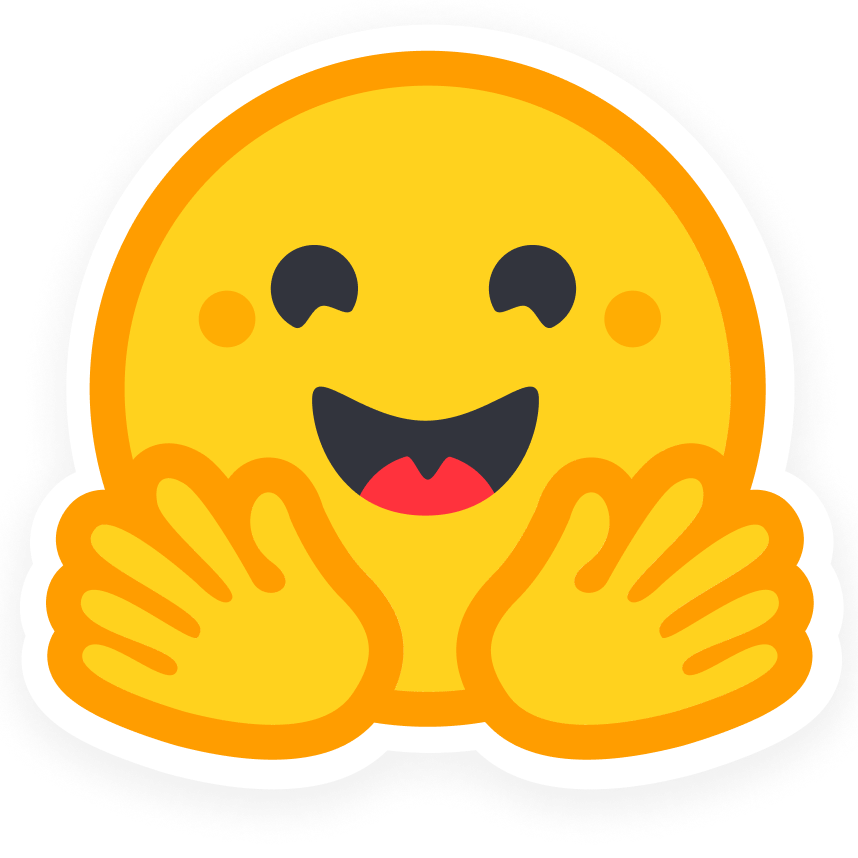}} \small \textbf{\mbox{Dataset Repository:}} huggingface.co/datasets/\\TokyoTechMagicYang/MSK-CRAFT
\end{abstract}


\section{Introduction}

Musculoskeletal (MSK) conditions are a major source of disability and rehabilitation need worldwide~\cite{cieza2020global}. Plain radiography remains widely used because it is accessible, inexpensive, and effective for visualizing osseous morphology, joint structure, fractures, and focal bone lesions. Depending on the clinical request, analysis may require detection, localization, measurement, grading, cross-image comparison, structured reporting, or recognition of insufficient evidence. Structured MSK radiograph assessment is therefore a family of heterogeneous, query-conditioned workflows rather than a fixed set of prediction targets.

\begin{figure*}[!t]
    \centering
    \includegraphics[width=0.98\linewidth]{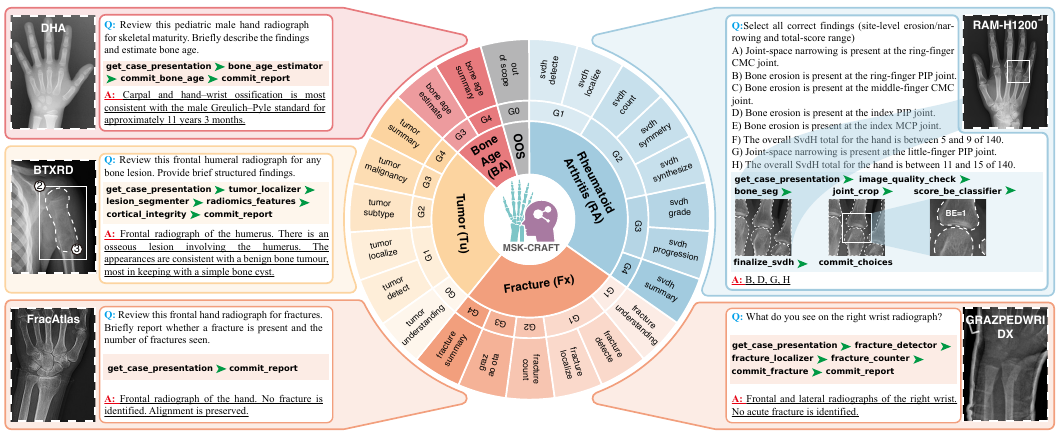}
    \caption{Overview of MSK-CRAFT. Representative task examples in MSK-CRAFT across four musculoskeletal radiograph analysis categories: bone-age estimation, rheumatoid arthritis assessment, bone tumor analysis, and fracture evaluation. Each example illustrates the radiographic inputs and multi-step tool chains required to produce concrete, clinically grounded outputs.}
    \label{fig:overview}
\end{figure*}

This heterogeneity is reflected in clinical tasks. The Sharp/van der Heijde (SvdH) method for rheumatoid arthritis evaluates site-level bone erosions and joint-space narrowing before aggregating composite damage scores~\cite{van2000read}. Bone-age assessment estimates skeletal maturity from pediatric hand radiographs~\cite{gertych2007bone}. Fracture analysis may require detection, localization, counting, and characterization~\cite{nagy2022pediatric,abedeen2023fracatlas}, while bone tumor assessment may involve lesion localization, malignancy classification, and subtype prediction~\cite{yao2025radiograph}. Bilateral, multi-view, and longitudinal studies further require cross-image comparison~\cite{ou2022sub,wang2023deep}. A general system must thus support Boolean decisions, ordinal grades, scalar estimates, spatial localizations, structured reports, and appropriate refusal.

Automated MSK radiograph analysis has advanced across individual task families. MURA evaluates abnormality classification~\cite{rajpurkar2017mura}; the Digital Hand Atlas supports bone-age assessment~\cite{gertych2007bone}; GRAZPEDWRI-DX and FracAtlas support fracture analysis~\cite{nagy2022pediatric,abedeen2023fracatlas}; BTXRD provides bone tumor assessment annotations~\cite{yao2025radiograph}; and RAM-H1200 supports joint-level rheumatoid arthritis assessment~\cite{yang2025ram,yang2026ram}. SKELEX and HandXFM explore transferable representations across MSK tasks~\cite{kim2026large,long2026handxfm}. However, these resources use predefined tasks, output spaces, and evaluation protocols. They do not directly evaluate whether a system can identify a requested task, select tools, integrate heterogeneous evidence, and produce a standardized case-level result.

Tool-using agents offer a mechanism for such a shared setting. Given a natural-language request and one or more radiographs, an agent may identify the assessment, select specialist tools, aggregate localized or cross-image evidence, and produce a structured output. It must also recognize when the anatomy, image quality, views, or tools are insufficient and refuse rather than fabricate an answer. Although orchestration cannot recover information absent from an image~\cite{mackic2026high}, it can coordinate heterogeneous inputs, task-specific analyses, evidence-sufficiency checks, and output generation.

Recent agent benchmarks provide complementary foundations. General frameworks examine planning, decision-making, and tool use~\cite{yao2022react,schick2023toolformer,liu2024agentbench,qin2023toolllm}. MedAgentBench and AgentClinic extend evaluation to electronic health records and simulated multimodal clinical interactions~\cite{jiang2025medagentbench,schmidgall2026agentclinic}. ABRA evaluates agents using radiology-viewer and DICOM-server tools, while MedCTA evaluates multimodal clinical tasks with clinician-validated tool trajectories~\cite{maksudov2026abra,ashraf2026medcta}. 
These benchmarks leave fine-grained MSK assessment using imperfect specialist imaging models underexplored, particularly regarding anatomical evidence binding, cross-step evidence tracking, and evidence-composition failures.

\begin{figure*}[t]
  \centering
  \includegraphics[width=\textwidth]{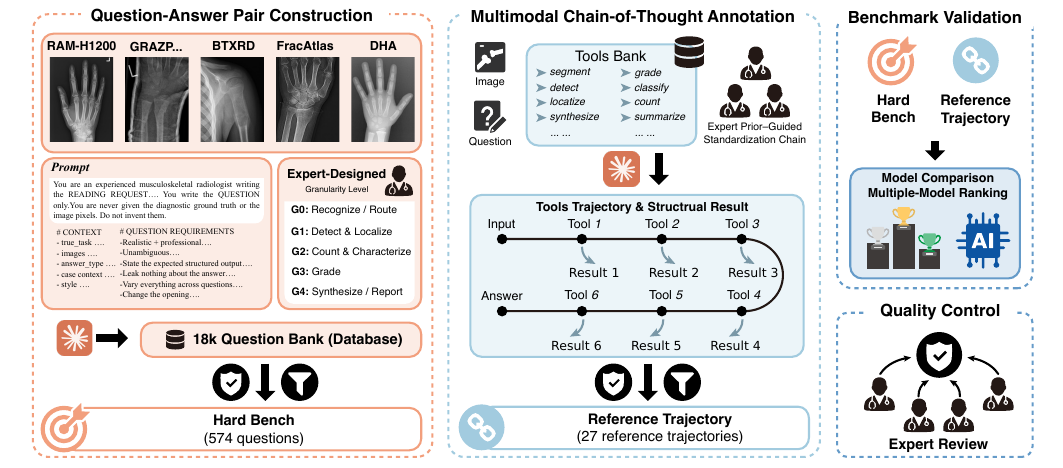}
  \caption{Overview of the benchmark construction pipeline. Radiographic question–answer pairs are generated at expert-defined granularity levels, augmented with tool-based multimodal reasoning trajectories, and validated through multi-model evaluation and expert review.}
  \label{fig:overview2}
\end{figure*}


To bridge this gap, we introduce \textbf{MSK-CRAFT}, to our knowledge the first
agent benchmark dedicated to structured MSK radiograph assessment. Using
upper-extremity radiographs together with selected unsupported cases for
out-of-scope routing and refusal, it defines five top-level tasks (rheumatoid
arthritis SvdH assessment, bone-age estimation, fracture analysis, bone tumor evaluation, and out-of-scope handling), organized into 23 subtasks and five
granularity levels (G0--G4) that progress from metadata understanding and
routing to localized assessment, quantitative and ordinal analysis, and
case-level synthesis. Built from curated subsets of five public datasets,
MSK-CRAFT comprises 18,351 question--answer pairs in the VQA-Bank and a
574-question Hard-Bench emphasizing fine-grained localization, structured
synthesis, longitudinal reasoning, evidence sufficiency, and refusal.

Agents access typed specialist tools under shared descriptions, schemas, and
reliability information, and each question is paired with a reference trajectory
template that specifies one admissible workflow while permitting alternative
valid paths. Beyond final-answer correctness, MSK-CRAFT evaluates task routing,
tool selection, argument grounding, evidence integration, refusal, calibration, and efficiency.

Our contributions are threefold:
\begin{itemize}
    \item \textbf{A unified, publicly grounded MSK agent benchmark.}
    We formulate structured MSK radiograph assessment across five top-level tasks, 23 subtasks, 27 raw question types, and five granularity levels (G0--G4). MSK-CRAFT contains a VQA-Bank of 18,351 question--answer pairs derived from 4,234 radiographic images and 4,654 case records across five public datasets, together with a 574-question Hard-Bench.

    \item \textbf{A tool environment with reference trajectories.}
    We provide typed tools for case understanding, task routing, specialist analysis, evidence aggregation, structured submission, and refusal under consistent access. Each raw question type is paired with a canonical reference trajectory template that represents one admissible, but not exclusive, workflow.

    \item \textbf{A process-aware evaluation framework.}
    We evaluate vision-language models and tool-using agents under a shared protocol covering answer correctness, tool use, calibration, refusal, and efficiency.
\end{itemize}

\section{Overview of MSK-CRAFT}

\begin{figure*}[t]
  \centering
  \includegraphics[width=\textwidth]{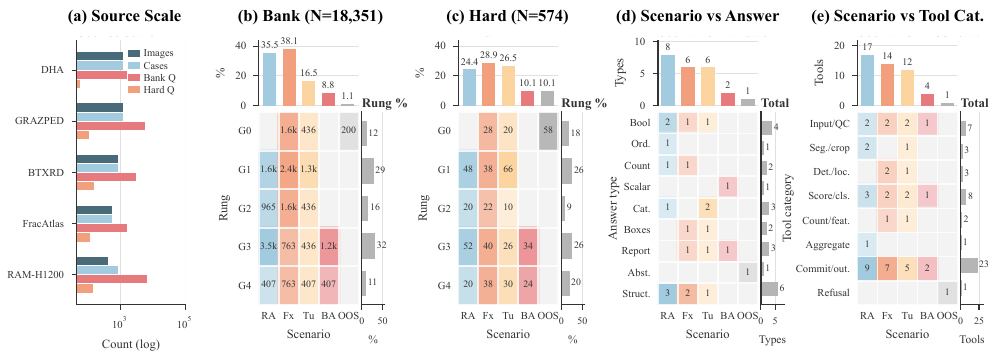}
  \caption{Data and task distribution of MSK-CRAFT.
  (a) Source-level numbers of selected images, case records, VQA-Bank
  questions, and Hard-Bench questions.
  (b--c) Top-level-task-by-granularity distributions for the
  18,351-question VQA-Bank and the 574-question Hard-Bench; upper and
  right bars show the corresponding task and granularity marginals.
  (d) Task-by-answer-type coverage over 23 subtasks consolidated from
  27 raw question types.
  (e) Task-by-tool-category coverage for the normalized tools represented
  in the reference trajectories. Cells contain raw nonzero counts;
  zero-valued cells are left unlabeled. RA, Fx, Tu, BA, and OOS denote
  rheumatoid arthritis, fracture, tumor, bone age, and out-of-scope,
  respectively.}
  \label{fig:data-distribution}
\end{figure*}

\subsection{Data Source Overview}
As shown in Fig.~\ref{fig:overview}, we collect five radiographic datasets with complementary clinical objectives and annotation types to construct MSK-CRAFT. For rheumatoid arthritis assessment, RAM-H1200~\cite{yang2026ram} provides posteroanterior hand radiographs with per-joint SvdH bone erosion (BE) and joint space narrowing (JSN) scores, and additionally supports longitudinal and bilateral comparison through repeated and paired examinations. For skeletal-maturity assessment, the Digital Hand Atlas~\cite{cao2000digital} provides pediatric hand radiographs with radiologist-assigned bone-age readings. Fracture cases are drawn from FracAtlas~\cite{abedeen2023fracatlas}, which provides upper-extremity radiographs with fracture-presence annotations, and GRAZPEDWRI-DX~\cite{nagy2022pediatric}, which further includes pediatric wrist fracture localization and AO/OTA fracture classification labels. For bone tumor assessment, BTXRD~\cite{yao2025radiograph} provides upper-extremity radiographs with benign–malignant labels, pathological subtypes, and lesion annotations. We additionally sample lower-extremity images from FracAtlas as out-of-scope cases for evaluating appropriate routing and refusal.
Specialist tools and benchmark images use source-specific disjoint splits, with patient-level separation where identifiers are available, dataset-level separation for bone age, and image-level separation otherwise. Full details are provided in the Appendix.

\subsection{Data Distribution}
\label{sec:data-distribution}

\paragraph{Overall composition.}
MSK-CRAFT is constructed from curated subsets of five public musculoskeletal
radiograph datasets. After source-specific eligibility filtering and
task-oriented selection, the benchmark pool contains 4,234 unique image files
and 4,654 case records, from which 18,351 question--answer pairs are derived
for the VQA-Bank; clinical experts selected 574 of these pairs for the Hard-Bench using
clinical quality, answerability, diagnostic coverage, and redundancy reduction as criteria,
independently of model evaluation results (as detailed in the Appendix). The benchmark defines five top-level tasks:
four in-scope clinical tasks (rheumatoid arthritis, fracture, bone tumor, and
bone-age assessment) and out-of-scope handling. These comprise 23 subtasks
consolidated from 27 raw question types, each assigned to one of five
granularity levels (G0--G4). Because one image may support multiple cases and
one case may yield multiple questions, these counts describe benchmark workload
rather than independent patients.

\paragraph{Composition and coverage.}
Fig.~\ref{fig:data-distribution} summarizes the distribution. The five sources
contribute complementary anatomy, age groups, and annotation types, each
supporting one clinical task (Fig.~\ref{fig:data-distribution}a), and the VQA-Bank spans all five tasks across the complete G0--G4 hierarchy
(Fig.~\ref{fig:data-distribution}b,c). The 23 subtasks cover nine answer types and draw on tools grouped into eight functional categories, from input and quality control to specialist analysis, aggregation, structured output, and refusal (Fig.~\ref{fig:data-distribution}d,e). The Hard-Bench is an intentionally reweighted subset that raises the representation of localization, structured reporting, longitudinal reasoning, calibrated refusal, and case-level synthesis. Full per-source and per-task statistics are provided in the Appendix.


\paragraph{Evaluation setting.}
We conduct the main evaluation on the Hard-Bench,
which covers a selected mix of tasks, sources,
and granularity levels.

\subsection{Agentic Tasks in MSK}
\subsubsection{Task Formulation.}
Each MSK-CRAFT task is defined as a tuple
\(
(Q, D, T^{*}, A^{*})
\).
Here, \(Q\) is a natural-language query describing a clinically motivated radiographic assessment and specifying the required output format. \(D\) is a case manifest containing one or more radiographs together with task-relevant metadata, such as laterality, projection, patient sex for bone-age assessment, or examination order for longitudinal comparison. \(T^{*}=\langle t_{1},\ldots,t_{K}\rangle\) denotes the reference tool-use trajectory, specifying an appropriate sequence of specialist tools for completing the task, and \(A^{*}\) is the structured reference answer derived from the source annotations. Depending on the task, \(A^{*}\) may represent a binary decision, anatomical site set, scalar estimate, ordinal grade, bounding box, categorical choice, comparative assessment, or structured report. At inference time, the agent observes only \((Q,D)\) and must autonomously select and compose tools from the MSK-CRAFT tool library to produce its final answer.

\subsubsection{Granularity Hierarchy.}
Following the progressive workflow of musculoskeletal radiograph interpretation,
MSK-CRAFT organizes questions into five granularity levels, ordered by the
amount of information required to reach the answer: \emph{G0} (metadata
understanding, task routing, and abstention), \emph{G1} (finding detection and
anatomical localization), \emph{G2} (counting and intermediate reasoning over
localized findings), \emph{G3} (fine-grained assessment such as ordinal grading,
skeletal-age estimation, and AO/OTA classification), and \emph{G4} (case-level
synthesis into structured reports). This hierarchy enables systematic evaluation
of increasingly demanding agent capabilities; per-level definitions and
representative tasks are given in the Appendix.

\subsection{Tool Library}
MSK-CRAFT provides 48 MCP-compatible tools covering case understanding, specialist image analysis, evidence aggregation, and structured submission. Details of the tool library and its implementations are provided in Appendix.



\subsection{Annotation Pipeline}
\subsubsection{Question--Answer Annotation.}

As shown in Fig.~\ref{fig:overview2}, we define the five granularity levels (G0--G4) according to the stepwise analytical workflow of real-world musculoskeletal radiograph assessment, progressing from case understanding and routing to increasingly fine-grained interpretation and case-level summarization. For each source dataset, benchmark questions are then constructed from expert-designed templates corresponding to the applicable granularity levels. The templates are instantiated using the underlying ground-truth annotations, and large language models are employed only to rewrite them into natural clinical language. The resulting question--answer pairs are reviewed by clinical experts before being incorporated into the benchmark question bank.

\subsubsection{Reference Trajectory Annotation.}

For each benchmark question, a multimodal large language model is provided with the corresponding image, question, and the complete analytical tool library to generate an executable tool-use trajectory. Instead of annotating free-form reasoning, MSK-CRAFT records the sequence of MCP tool invocations together with their intermediate structured outputs. The generated trajectories are subsequently reviewed by domain experts, corrected when necessary, and standardized into one canonical reference trajectory template per raw question type, yielding the reference trajectories used for evaluation.

\begin{table*}[t]
\centering
\caption{
Main results on MSK-CRAFT and comparison with the deterministic
Reference Workflow.
The four rightmost metrics are computed on the identical subset of
414 questions covered by the Reference Workflow.
We report overall and granularity-wise answer accuracy
(ans\_acc), tool-use trajectory quality, calibration, and efficiency.
Higher is better except for ECE ($\downarrow$).
Any, In, and Prefix denote Tool-Any-Order, Tool-In-Order, and Reference-Prefix Agreement (measured by the longest matching prefix of the tool-use trajectory), respectively.
The best and second-best results among tool-using agents are highlighted
in \textbf{bold} and \underline{underlined}, respectively.
}
\label{tab:combined_results}

\resizebox{\textwidth}{!}{
\setlength{\tabcolsep}{3pt}
\begin{tabular}{
    >{\arraybackslash}p{3.5cm}
    *{9}{>{\centering\arraybackslash}p{0.8cm}}
    >{\centering\arraybackslash}p{1.4cm}
    *{4}{>{\centering\arraybackslash}p{1.1cm}}
}
\toprule

&
\multicolumn{6}{c}{\textbf{Answer Accuracy (ans\_acc)}}
&
\multicolumn{3}{c}{\textbf{Tool Trajectory}}
&
\multicolumn{1}{c}{\textbf{Reliability}}
&
\multicolumn{4}{c}{\textbf{Covered Subset (N=414)}}
\\

\cmidrule(lr){2-7}
\cmidrule(lr){8-10}
\cmidrule(lr){11-11}
\cmidrule(lr){12-15}

\textbf{Model / Method}
&
\textbf{AVG}
&
$\mathbf{G_0}$
&
$\mathbf{G_1}$
&
$\mathbf{G_2}$
&
$\mathbf{G_3}$
&
$\mathbf{G_4}$
&
\textbf{Any}
&
\textbf{In}
&
\textbf{Prefix}
&
\textbf{ECE$\downarrow$}
&
\textbf{Eff.}
&
\textbf{acc@N}
&
\textbf{Std.Acc.}
&
\textbf{mScore}
\\

\midrule
\multicolumn{15}{l}{\textit{Deterministic workflow}} \\
\midrule

Reference Workflow
& -- & -- & -- & -- & -- & --
& -- & -- & -- & --
& 0.88 & 0.58 & 0.61 & 0.67
\\

\midrule
\multicolumn{15}{l}{\textit{Vision-only baseline}} \\
\midrule


Qwen3-VL-235B-A22B
& 0.36 & 0.90 & 0.28 & 0.36 & 0.23 & 0.09
& -- & -- & -- & 0.60
& -- & 0.35 & 0.40 & 0.46
\\

\midrule
\multicolumn{15}{l}{\textit{Tool-using agents}} \\
\midrule

Gemini-3.1-Flash-Lite
& \underline{0.57} & \underline{0.92} & 0.50
& 0.60 & \textbf{0.55} & 0.31
& 0.78 & 0.77 & 0.38 & 0.34
& 0.88 & 0.55 & 0.58 & 0.61
\\

Gemini-3.5-Flash
& \textbf{0.58} & \textbf{0.93} & \textbf{0.55}
& 0.60 & \underline{0.54} & \textbf{0.35}
& \textbf{0.82} & \textbf{0.81} & 0.27
& 0.32
& 0.77 & \textbf{0.58} & \textbf{0.61} & \textbf{0.65}
\\

Qwen3-VL-235B-A22B
& 0.54 & 0.89 & 0.50 & \textbf{0.69}
& 0.43 & \underline{0.34}
& \underline{0.81} & \underline{0.80} & \textbf{0.53}
& 0.37
& \textbf{0.93} & 0.55 & 0.57 & \underline{0.64}
\\

MiniMax-M3
& 0.52 & 0.81 & \underline{0.51}
& 0.59 & 0.48 & 0.29
& 0.75 & 0.73 & 0.40 & 0.28
& 0.89 & 0.49 & 0.51 & 0.56
\\

Kimi-K2.6
& \textbf{0.58} & 0.90 & \textbf{0.55}
& 0.64 & \textbf{0.55} & 0.31
& \textbf{0.82} & \textbf{0.81} & 0.37
& \underline{0.23}
& 0.85 & \underline{0.57} & \underline{0.60} & \underline{0.64}
\\

Claude-Sonnet-5
& 0.53 & 0.85 & 0.48 & 0.63 & 0.49 & 0.32
& 0.79 & 0.78 & 0.34 & \textbf{0.20}
& 0.85 & 0.55 & 0.57 & 0.62
\\

Gemma-4-31B
& 0.56 & \textbf{0.93} & \underline{0.51}
& \underline{0.67} & 0.47 & 0.25
& 0.76 & 0.76 & \underline{0.43}
& 0.29
& \underline{0.90} & 0.54 & 0.56 & 0.62
\\

Step-3.7-Flash
& 0.50 & 0.83 & 0.42 & 0.60 & 0.49 & 0.23
& 0.72 & 0.72 & 0.36 & 0.38
& 0.88 & 0.44 & 0.47 & 0.50
\\

Qwen3.6-35B-A3B
& 0.56 & 0.90 & \underline{0.51}
& 0.61 & 0.49 & 0.32
& 0.71 & 0.70 & 0.35 & 0.30
& 0.87 & 0.50 & 0.52 & 0.55
\\

GPT-5.4-Nano
& 0.47 & 0.68 & 0.37 & 0.65 & 0.50 & 0.25
& 0.73 & 0.73 & 0.33 & 0.26
& 0.85 & 0.43 & 0.45 & 0.48
\\

\bottomrule
\end{tabular}
}
\end{table*}

\subsubsection{Quality Control.}

We implemented a two-stage quality-control procedure to ensure the correctness, consistency, and domain validity of the constructed samples. First, automated checks were used to verify schema completeness, identifier consistency, answer formatting, and alignment among the source input, reference answer, and supporting evidence. Samples with missing fields, inconsistent traces, or conflicting information were flagged for further examination.

Second, domain experts reviewed the flagged cases together with a subset of the remaining samples. Each case was assessed for answer correctness, evidence consistency, completeness, and domain plausibility. Potential errors and ambiguities were discussed on an item-by-item basis. Samples requiring correction were revised and subsequently re-examined, while cases with unresolved critical issues were excluded from the final dataset. Decision logs and version histories were maintained to document identified issues, revision rationales, and final decisions, ensuring that the quality-control process remained traceable and reproducible. Details are provided in the Appendix.

An independent clinical expert reviewed the Hard-Bench and agreed with the benchmark references on 565 of 574 question--answer pairs (98.43\%) and 549 of 574 reference tool trajectories (95.64\%). Further details of the expert review are provided in the Appendix.

\section{Benchmark and Results}

\noindent\textbf{Evaluation metrics.}
Every question is scored at three levels: answer, trajectory, and reliability.
Answers are graded by five typed operators (exact match for strings and
categories, tolerance closeness for scalars, rank distance for ordinal grades,
$F_1$ for sets, and IoU for boxes), from which composite outputs such as
per-site grade vectors, SvdH subtotals, and structured reports are scored
field-wise; a correct refusal on an out-of-scope case receives full credit, and
refusal on an in-scope case receives none. Each answer yields a strict
correctness $y\in\{0,1\}$ and a graded score $s\in[0,1]$, from which we report
ans\_acc (strict accuracy), Std.\ Acc.\ (under clinically
motivated tolerance bands), and mScore (mean graded score) over
gradeable terminals, together with acc@N, which counts a missing
terminal as incorrect. Against the reference trajectory, we report Tool-Any-Order, Tool-In-Order, and Reference-Prefix Agreement
(order-agnostic tool-set recall, longest common subsequence, and longest
matching prefix), and for reliability we report ECE and efficiency (trajectory parsimony that penalizes over-calling). Final answers are scored independently of reference trajectory agreement. Answer metrics are primary and trajectory metrics diagnostic; formal definitions, including the efficiency formula and the tolerance bands, are provided in the Appendix.

\noindent\textbf{Evaluation methods.}
All results are reported on the frozen 574-question Hard-Bench unless noted
otherwise. We evaluate ten backbones as adaptive tool-using agents: Gemini-3.1-Flash-Lite~\cite{googledeepmind2026gemini31flashlite}, Gemini-3.5-Flash~\cite{googledeepmind2026gemini35flash}, Claude-Sonnet-5~\cite{anthropic2026claudesonnet5}, GPT-5.4-Nano~\cite{openai2026gpt54nano}, Step-3.7-Flash~\cite{stepfun2026step37flash}, Kimi-K2.6~\cite{moonshotai2026kimik26}, MiniMax-M3~\cite{minimax2026m3},
Gemma-4-31B~\cite{gemmateam2026gemma4technicalreport}, Qwen3-VL-235B-A22B~\cite{bai2025qwen3vltechnicalreport}, and Qwen3.6-35B-A3B~\cite{qwen2026qwen36}. Qwen3-VL-235B-A22B~\cite{bai2025qwen3vltechnicalreport} is additionally evaluated without tool access using the same case manifest and radiographs, providing a matched vision-only baseline. The vision-only baseline uses the same prompt as its tool-using counterpart, except for tool-related instructions.

We also evaluate a deterministic tool-only baseline, termed the \emph{Reference Workflow}, on the 414 questions for which its deterministic implementation is available. It executes the expert-reviewed, task-type-conditioned trajectory using the same imperfect specialist tools as the agents, without adaptive planning. It is therefore a fixed routing-and-argument reference.
All adaptive agents in the main benchmark use a ReAct-style loop~\cite{yao2022react}, a budget of ten tool calls, identical case manifests, tool descriptions, and reliability metadata, and greedy decoding at temperature zero. Specialist tools are not trained on the benchmark images they serve, and reliability values are estimated on held-out validation partitions. Additional implementation details are provided in the Appendix.

\subsection{Overall Performance}

Structured MSK assessment is demanding: a single case may require localized findings, ordinal and scalar estimates, multi-image comparison, and multi-site aggregation. MSK-CRAFT turns this difficulty into a discriminating benchmark and isolates a clear \emph{composition gap}: with identical access to typed specialist tools, agents often discover and call the right specialists, yet struggle to bind evidence to the correct anatomy, maintain state across steps, aggregate multi-site findings, and commit a calibrated answer. We report along three axes: difficulty, trajectory, and reliability.

\begin{table}[!t]
\centering
\caption{Orchestration-mode ablation on MSK-CRAFT
with Qwen3-VL-235B-A22B, reporting answer accuracy,
tool-trajectory fidelity, efficiency, and token consumption.
\textbf{acc@N} counts a missing terminal as wrong, ensuring
comparability across strategies with different completion rates. \textbf{Ans.} denotes the number of gradeable answers.}
\label{tab:orchestration_modes}

\resizebox{\linewidth}{!}{
\begin{tabular}{
    >{\arraybackslash}p{3.3cm}
    *{2}{>{\centering\arraybackslash}p{0.9cm}}*{1}{>{\centering\arraybackslash}p{0.5cm}}*{2}{>{\centering\arraybackslash}p{0.6cm}}*{1}{>{\centering\arraybackslash}p{0.5cm}}
}
\toprule
& \multicolumn{3}{c}{\textbf{Accuracy (N=574)}}
& \multicolumn{2}{c}{\textbf{Trajectory}}
& \textbf{Cost} \\
\cmidrule(lr){2-4}\cmidrule(lr){5-6}\cmidrule(lr){7-7}
\textbf{Strategy}
& \textbf{ans\_acc} & \textbf{acc@N} & \textbf{Ans.}
& \textbf{Prefix} & \textbf{Eff.}
& \textbf{kTok} \\
\midrule
ReAct (baseline)      & 0.541 & 0.517 & 549 & 0.53 & 0.92 & \textbf{80} \\
+ Instruction Following  & \textbf{0.545} & \textbf{0.540} & \textbf{569} & \textbf{0.93} & \textbf{0.94} & 97 \\
Plan-and-Execute  & 0.474 & 0.390 & 473 & 0.31 & 0.72 & 286\\
Reflexion         & 0.480 & 0.462 & 552 & 0.43 & 0.86 & 180 \\
\bottomrule
\end{tabular}}
\end{table}

\paragraph{MSK-CRAFT remains challenging for frontier MLLMs, and tool access enhances their capabilities.}
All ten tool-using agents beat the vision-only baseline (0.36 vs.\ 0.47--0.58). 
With the same Qwen3-VL-235B-A22B backbone, conditional answer accuracy increases from 0.36 to 0.54.
The gain is granularity dependent, with improvements across G1--G4 ($+0.22$, $+0.33$, $+0.20$, and $+0.25$, respectively), while routing (G0) remains comparable (0.90 vs.\ 0.89). The task nonetheless stays unsolved: the strongest agent reaches only 0.58 and case-level synthesis (G4) tops out at 0.35. Tools handle finding and retrieving local evidence; the residual difficulty is composing it into a case-level decision.

\begin{figure*}[!t]
  \centering
  \includegraphics[width=\textwidth]{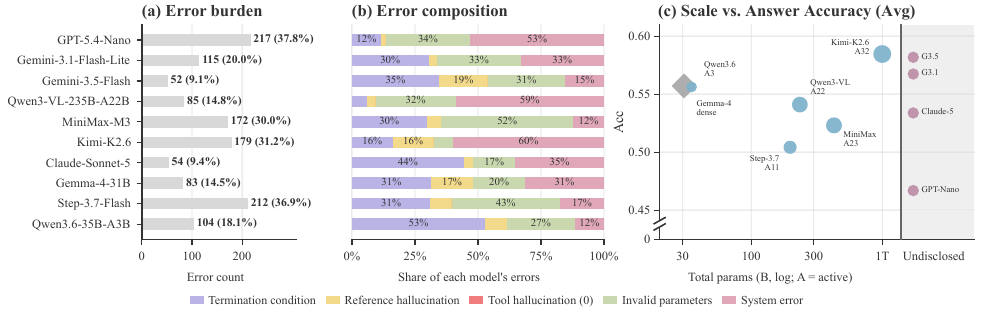}
  \caption{Error analysis across models. (a) Total error counts and rates, (b) error-type distributions, and (c) the relationship between model scale and average accuracy, with models of undisclosed parameter size shown separately. Marker size indicates active parameters.}
  \label{fig:Error-Analysis}
\end{figure*}

We further ablate agentic strategies on MSK-CRAFT in Table~\ref{tab:orchestration_modes}, including reference-workflow instruction under ReAct, plan-and-execute~\cite{He_2025}, and reflection~\cite{shinn2023reflexionlanguageagentsverbal}. Reference-workflow instruction substantially improves trajectory agreement but yields only marginal gains in conditional answer accuracy, while long-horizon tasks remain challenging. More extensive planning and reflection also increase token consumption (kTok) while lowering answer accuracy.

\paragraph{Agents recover the required tools; composition is where the difficulty concentrates.}
The main bottleneck lies in composition rather than tool discovery. Tool-Any-Order and Tool-In-Order average 0.77 and 0.76 while Prefix averages 0.38: agents recover the required specialists and their dependencies but deviate from the canonical sequence via extra calls, alternative paths, or argument errors. On the 414-question covered subset, tool use improves Qwen's answer accuracy from 0.35 to 0.55 and mScore from 0.46 to 0.64. The best agents reach 0.58 answer accuracy and 0.65 mScore, comparable to the Reference Workflow (0.58/0.67) along different trajectories; Gemini-3.5-Flash, for example, pairs a top Tool-In-Order (0.81) with the lowest Prefix (0.27) at the joint-best accuracy (0.58).
The reference trajectory defines a standardized execution workflow, but successful assessment does not require reproducing it exactly. Tool-Any-Order credits the use of reference tools regardless of their execution order.
The gap between trajectory fidelity and answer accuracy suggests that recovering the required evidence dependencies is more important than exactly reproducing the reference trajectory.
Residual failures concentrate in anatomical binding, cross-step grounding, and multi-site aggregation.

\paragraph{Tool access improves calibration.}
Tool use markedly improves calibration. Expected calibration error decreases from 0.60 for the vision-only baseline to 0.20--0.38 for tool-using agents, and from 0.60 to 0.37 under the matched Qwen backbone, suggesting that tool-augmented assessment supports more reliable confidence estimation. Calibration is nonetheless distinct from accuracy: one of the most accurate agents, Kimi-K2.6 (0.58), records an ECE of 0.23, whereas the best-calibrated agent, Claude-Sonnet-5 (ECE 0.20), reaches an accuracy of 0.53. 
On the 414-question covered subset, workflow efficiency ranges from 0.77 to 0.93. Qwen3-VL-235B-A22B achieves the highest efficiency (0.93), exceeding the deterministic Reference Workflow (0.88), while Gemini-3.1-Flash-Lite matches the Reference Workflow (0.88). Both agents achieve an acc@414 of 0.55, compared with 0.58 for the Reference Workflow, indicating that higher workflow efficiency does not necessarily translate into higher answer accuracy.

\subsection{Error Analysis}
\label{sec:error_analysis}

Despite the gains from combining specialist perception with agent-mediated tool use, conditional answer accuracy remains between 0.47 and 0.58 and the best G4 accuracy is only 0.35, motivating an analysis of the residual gap.
We separate episode-level completion from call-level execution because they use different denominators, and a single episode may contain multiple failed tool calls.
Among 5,740 model–question episodes, 334 (5.8\%) ended without either a gradeable terminal response or a deliberate refusal. Across the same traces, we identified 939 failed tool-call events, including 403 schema-invalid arguments, 103 invalid or stale cross-step references, and 433 backend errors.
No agent invoked an out-of-registry tool, and no final response was unparseable. Agents nevertheless recover most required tools and dependencies (Tool-Any-Order and Tool-In-Order average approximately 0.77 and 0.76), while Reference-Prefix Agreement averages only 0.38. Gemini-3.5-Flash achieves one of the highest overall accuracies (0.58) despite the lowest Prefix agreement (0.27).

The orchestration ablation further separates trajectory agreement from answer quality. Adding reference-workflow instructions increases Prefix agreement from 0.53 to 0.93 and gradeable answers from 549 to 569, but yields only a marginal improvement in conditional accuracy (0.541 to 0.545). End-to-end accuracy increases from 0.517 to 0.540, primarily reflecting improved answer coverage rather than higher conditional accuracy. Incorrect traces instead expose an evidence-composition gap: wrong site or laterality binding, ordinal-scale confusion, stale region or study references, incomplete or duplicated aggregation, and failure to refuse unsupported requests. Backend errors and incomplete specialist coverage suggest remaining tool-stack headroom, whereas invalid arguments, stale references, aggregation errors, and non-termination expose agent-side weaknesses in grounding, state maintenance, and structured submission. 
This distinction is diagnostic rather than strictly causal.
Together, the results reveal a central limitation of the evaluated LLM agents:
even when they identify the relevant tools and receive stronger workflow supervision, they remain unreliable at binding intermediate evidence. 
By separating tool discovery, execution fidelity, evidence composition, termination, and tool-side failures, MSK-CRAFT provides both a challenging benchmark and a diagnostic account of where future multimodal agents must improve.

\section{Conclusions}

We introduced \textbf{MSK-CRAFT}, a benchmark for tool-using agents in structured musculoskeletal radiograph assessment. It combines $18{,}351$ question--answer pairs from five public radiographic datasets with a hierarchical task design, specialist tools, and reference tool-use trajectories, enabling controlled evaluation of routing, localization, quantification, aggregation, and abstention.
Across ten backbones, our results demonstrate the benefits of combining \emph{specialist perception with agent-mediated tool use}. Every tool-using agent outperforms the vision-only baseline, yet the strongest reaches only 0.58. A central bottleneck is workflow composition: agents often identify the required tools but struggle to integrate the resulting evidence, with residual failures concentrated in case-level synthesis, anatomical binding, cross-step state maintenance, and multi-site aggregation. Tools also improve confidence calibration, reducing expected calibration errors.
MSK-CRAFT therefore provides a diagnostic testbed for standardized, traceable, and auditable MSK agents. Future work will expand anatomical and imaging coverage, improve localization and cross-image reasoning, and develop training methods that close the composition gap. Independent clinical validation in the intended care settings will be needed to assess suitability for deployment.

\section*{Acknowledgments}
This work was supported by RIKEN Incentive Research Projects 2026 and also by JST BOOST, Japan Grant Number JPMJBS2426.



\bibliography{aaai2027}


\newpage

\appendix





\makeatletter
\setlength{\@dblfptop}{0pt}
\setlength{\@dblfpsep}{12pt plus 2pt}
\setlength{\@dblfpbot}{0pt plus 1fil}
\makeatother

\section{Tool Library}
\label{app:tool_library}

MSK-CRAFT provides 48 MCP-compatible tools covering
the workflow of structured musculoskeletal radiograph
assessment. As summarized in Table~\ref{tab:tool_library},
the tools are organized into functional categories spanning
case understanding, anatomical perception, specialist image
analysis, quantitative analysis, comparison and aggregation,
reliability and routing, and terminal submission.
Agents can compose task-specific tools to retrieve case
information, analyze radiographic findings, perform
quantitative measurements, integrate intermediate results,
and produce structured outputs.

Perception and specialist-analysis tools are deep learning
models and the remaining tools are deterministic; all tools
are exposed through typed MCP interfaces that enable
heterogeneous models and algorithms to be orchestrated
within a unified framework.

\begin{table*}[!t]
\centering
\caption{Overview of the 48 MCP-compatible tools provided by MSK-CRAFT.}
\label{tab:tool_library}

\resizebox{\textwidth}{!}{
\setlength{\tabcolsep}{4pt}
\begin{tabular}{
p{3.2cm}
p{0.5cm}
p{4.6cm}
p{4.8cm}
p{2cm}
p{3.6cm}
}
\toprule
\textbf{Category} &
\textbf{\#} &
\textbf{Scope} &
\textbf{Representative Tools} &
\textbf{Output} &
\textbf{Implementation} \\
\midrule

Case Understanding &
2 &
Case presentation and image-quality assessment &
\texttt{get\_case\_presentation},
\texttt{image\_quality\_check}
&
Metadata
&
Rule-based
\\

Anatomical Perception &
4 &
Anatomical segmentation and ROI extraction &
\texttt{bone\_seg},
\texttt{joint\_crop}
&
Mask / ROI
&
SAM, segmentation networks
\\

Specialist Analysis &
10 &
Task-specific detection, localization, grading, classification, and estimation &
\texttt{score\_be\_classifier},
\texttt{fracture\_detector},
\texttt{bone\_age\_estimator}
&
Label / Grade / Box / Scalar
&
RAD-DINO, YOLO, fine-tuned models
\\

Quantitative Analysis &
7 &
Image measurement and feature extraction &
\texttt{jsw\_measure},
\texttt{radiomics\_features}
&
Scalar / Feature
&
Image processing, radiomics
\\

Comparison \& Aggregation &
2 &
Longitudinal comparison and structured score aggregation &
\texttt{register\_pair},
\texttt{finalize\_svdh}
&
Score / Code
&
Registration, rule-based
\\

Reliability \& Routing &
2 &
Tool reliability and out-of-scope routing &
\texttt{tool\_reliability\_query},
\texttt{refuse\_with\_reason}
&
Decision
&
Rule-based
\\

Terminal Submission &
21 &
Task-specific structured answer submission &
\texttt{commit\_report}
&
Structured answer
&
Schema validation
\\

\bottomrule
\end{tabular}}
\end{table*}

\section{Data and Task Quality Control}
\label{app:quality-control}

\subsection{Scope of Expert Review}

During benchmark construction, automatic checks flagged records for review. Experts examined
flagged cases and a subset of the remaining samples against the source radiographs,
available annotations, and case metadata. A separate retrospective analysis of the exported
benchmark examined field completeness and the links between images, cases, and questions.

Reviewers examined the source case, its question and reference answer, and the proposed
tools and scoring rule. They checked whether the evidence supported an answer at the
requested granularity and whether the scoring rule could distinguish the intended answer.

The Detailed Data Distribution section counts images by unique file path, cases by benchmark
case identifier, and questions by question--answer pair. An image can appear in several
cases, and a case can contribute several questions.

\subsection{Review Materials and Fixed Reading Order}

The review unit was a complete question--answer instance in its source
context, rather than an isolated question string. The materials considered
together were: (i) the source radiograph or ordered image set; (ii) the
available dataset annotation and case metadata; (iii) case grouping,
laterality, and examination order when present; (iv) the task scenario,
subtask, and requested granularity; (v) the generated question; (vi) the
reference answer and intended answer type; and (vii) the proposed tool role and
scoring target. This packet allowed reviewers to distinguish a wording problem
from an error inherited from the source record or case construction.

Review proceeded in a fixed semantic order. Reviewers first established that
the image or image set matched the intended case and task. They then assessed
whether the question was answerable from the available evidence, whether its
clinical referents were unambiguous, whether the reference answer was
supported and complete, and whether all related answer fields were mutually
consistent. Scorability and tool suitability were considered only after the
clinical content had been accepted. This order reduces the risk of accepting a
well-formed question whose answer is not actually supported by its source.

\subsection{General Expert Review Criteria}

\noindent\textbf{Source grounding.}
Reviewers matched the anatomy, projection, side, and images to the task. They checked
whether the radiographs and source annotations supplied the information needed at the
requested granularity. They flagged questions that required missing clinical history, views,
follow-up images, or labels.

\noindent\textbf{Question formulation.}
Each question had to make a single request, refer unambiguously to the relevant anatomy and
time points, and avoid wording that revealed the answer. Reviewers revised or excluded
questions that combined incompatible tasks or asked for details beyond the source evidence.

\noindent\textbf{Reference-answer validity.}
Reviewers checked the answer against the source evidence and the requested format. A
detection question required a presence decision. A structured summary also required the
applicable location, count, classification, or comparison fields. Reviewers checked units,
category meanings, the number of entries, and agreement between narrative and structured
fields.

\noindent\textbf{Clinical and cross-field consistency.}
Reviewers read related fields together. They checked that locations and subtypes agreed with
the presence label, counts matched the listed findings, and summaries agreed with their
component answers. They recorded findings at the level of detail supported by the source.

\subsection{Task-Specific Checks}

\noindent\textbf{SvdH scoring.}
Reviewers checked the hand, joint, and scoring axis for bone erosion and joint-space narrowing. They examined component grades and totals and verified the order of examinations and direction of change in longitudinal comparisons.

\noindent\textbf{Bone age.}
Reviewers matched the radiograph to its source age record, distinguished chronological age from skeletal age, and checked the unit and precision of the reference estimate.

\noindent\textbf{Fractures and bone tumors.}
For fractures, reviewers compared presence, count, location, side, and classification against the source annotation. For tumors, they checked lesion location, malignancy, and subtype at the level of specificity supported by the source. In both tasks, localization and classification fields had to be consistent with the presence label.

\noindent\textbf{Multi-image and out-of-scope cases.}
For bilateral and longitudinal questions, reviewers checked image membership, laterality, examination order, and the direction of the reported comparison. Where patient identity could not be verified, the review unit was the source case. For an unsupported assessment, the reference response was an explicit refusal.

\subsection{Review Dispositions and Adjudication}

The expert-review workflow used three possible dispositions:
\emph{retain}, \emph{revise and re-review}, or \emph{exclude}. An item was
retained when its source association, question, answer, and task interpretation
were jointly acceptable. Revision was used when the source evidence remained
valid but the question wording, answer normalization, structured fields, or
workflow metadata could be corrected without inventing information. Exclusion
was used when the evidence was insufficient, the source--answer contradiction
could not be resolved, the multi-image association was uncertain, or no unique
gradeable answer could be supported.

Review issues were grouped by their earliest affected layer: source linkage,
case construction, task definition, question formulation, reference answer,
multi-image consistency, scoring specification, or workflow metadata. A
wording-only revision did not authorize a change to the clinical answer.
Conversely, a source-level or template-level correction required
reconsideration of all dependent questions rather than patching a single
surface form. Revised items were returned to the same source context for
re-review.

Questions requiring interpretation were discussed against the source
documentation and the adopted task convention. The conservative adjudication
rule was to retain the most specific answer directly supported by the evidence;
if two materially different answers remained equally plausible, the item was
not treated as uniquely scorable. Reviewers reached these construction-stage
decisions by consensus.

Per-round candidate counts are unavailable for estimating first-pass acceptance
or revision rates during construction. The final subsection of this section
describes the independent review protocol for the completed Hard-Bench.

\subsection{Tools, Reference Workflows, and Claim Boundaries}

Experts assessed whether the intended tool role and answer form were
appropriate for the clinical task. The conceptual check asked whether the
proposed operation was relevant, whether its required information was
available in the case, whether its intended output could support the reference
answer, and whether the terminal answer matched the declared answer form.
This review can detect an obviously irrelevant tool or an incompatible output
type, but it does not establish that arguments, intermediate artifacts, and
execution states are valid for every instance.

Reference workflows are consequently treated as structured descriptions of
one plausible reasoning route, not as the unique correct route and not as
exhaustively replay-validated gold trajectories. Agents may reach the same supported final answer through a different admissible sequence. Final-answer evaluation is therefore the primary outcome; tool- or trajectory-level summaries are descriptive unless their executable contracts have been separately verified.

\begin{table*}[t]
  \centering
  \caption{\textbf{Expert-review checklist.}
  These checks summarize the completed content review; they do not constitute
  an automated release test.}
  \label{tab:expert-review-checklist}
  \small
  \renewcommand{\arraystretch}{1.10}
  \begin{tabularx}{\textwidth}{@{}lXX@{}}
    \toprule
    \textbf{Review item} & \textbf{Core expert check}
      & \textbf{Disposition} \\
    \midrule
    \textbf{Source and case grounding}
      & Correct image/case, anatomy, view, laterality, and multi-image
        membership/order; requested evidence is available.
      & Correct a verifiable association; otherwise exclude. \\
    \textbf{Question and answerability}
      & One unambiguous, non-leading request at a granularity supported by the
        source evidence.
      & Revise wording and re-review; exclude if the request remains
        unsupported. \\
    \textbf{Reference answer}
      & Answer type, units, granularity, completeness, and prose--structure
        agreement match the question and source.
      & Correct from source evidence and re-review; exclude if no unique answer
        is supportable. \\
    \textbf{Clinical consistency}
      & Presence, location, count, classification, temporal comparison, and
        summary fields are mutually compatible.
      & Resolve the earliest affected layer and propagate the correction. \\
    \textbf{Scoring suitability}
      & The requested output and reference answer define a clinically
        meaningful, uniquely gradeable target.
      & Clarify or normalize the scoring specification and re-review. \\
    \textbf{Tool/workflow plausibility}
      & The proposed operation is clinically relevant and its intended output
        can support the answer.
      & Revise workflow metadata; do not infer executable validity. \\
    \bottomrule
  \end{tabularx}
\end{table*}

\subsection{Independent Review Protocol for the Hard-Bench}
\label{app:hard-bench-agreement}

Two clinical experts jointly reviewed the reference answers using the source annotations
and scoring protocols. After benchmark construction, a third clinical expert independently
reviewed all 574 Hard-Bench questions, assessing each question--answer pair and its
reference tool trajectory separately. For each review target, we calculated observed
agreement as the proportion of questions for which the expert agreed with the benchmark
reference.

\section{Detailed Data Distribution}
\label{app:data-distribution}

\subsection{Statistical Units and Overall Scale}

The retained source pool contains 4,234 unique radiographic image files and
4,654 source-case records. From this pool, MSK-CRAFT derives 18,351
question--answer pairs for the VQA-Bank and selects 574 questions for the Hard-Bench. The benchmark covers five task scenarios, 23 displayed subtasks
consolidated from 27 raw question types, five granularity levels (G0--G4),
nine answer types, and 35 normalized reference tools grouped into eight
functional categories. The counts represent benchmark workload, not 18,351
independent patients or examinations. The Hard-Bench is a selected diagnostic
set derived from the VQA-Bank.

\begin{figure*}[!t]
  \centering
  \includegraphics[width=\textwidth,height=0.76\textheight,keepaspectratio]{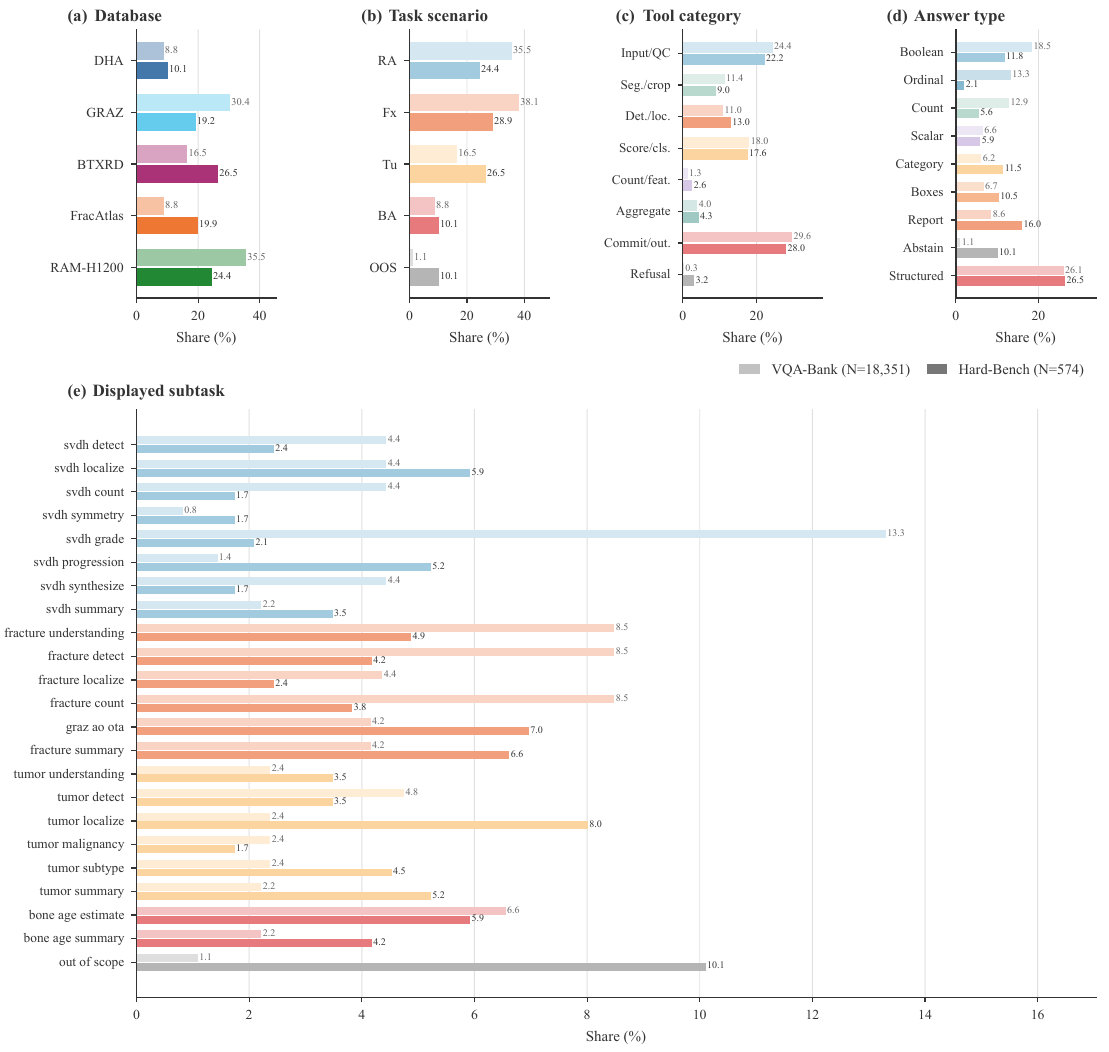}

  \caption{\textbf{VQA-Bank and Hard-Bench feature distributions.}
  Each panel directly compares the 18,351-question VQA-Bank (light bars) with
  the 574-question Hard-Bench (solid bars) for (a) source database,
  (b) task scenario, (c) functional tool category, (d) answer type, and
  (e) all 23 displayed subtasks consolidated from 27 raw question-type
  labels. Database, scenario, answer-type, and displayed-subtask percentages
  use questions as their within-set denominator. Tool-category percentages
  use unique question--tool-category links because one reference trajectory
  can contain multiple tool categories.}
  \label{fig:bank-hard-distributions}
\end{figure*}

\subsection{Source and Task Composition}

The five source datasets play complementary, task-specific roles. At the
image level, DHA contributes 1,203 images (28.4\%),
GRAZPEDWRI-DX 1,201 (28.4\%), BTXRD 872 (20.6\%), FracAtlas
551 (13.0\%), and RAM-H1200 407 (9.6\%). Their question allocation is
markedly different: RAM-H1200 contributes 6,520 questions (35.5\%),
GRAZPEDWRI-DX 5,574 (30.4\%), BTXRD 3,023 (16.5\%), FracAtlas
1,624 (8.8\%), and DHA 1,610 (8.8\%). Thus, the two largest image sources,
DHA and GRAZPEDWRI-DX, jointly represent 56.8\% of images but 39.1\% of
questions, whereas RAM-H1200 represents only 9.6\% of images but more than
one third of the VQA-Bank.

This difference is produced by source-dependent task amplification. The mean
numbers of questions per image are 1.34 for DHA, 4.64 for
GRAZPEDWRI-DX, 3.47 for BTXRD, 2.95 for FracAtlas, and 16.02 for
RAM-H1200. The largest and smallest yields therefore differ by 12.0-fold.
At the source-case level, the corresponding means are 1.34, 4.64, 3.47,
2.92, and 7.93. The smaller image-to-case gap for the first four sources
reflects near one-to-one image--case organization, whereas the RAM-H1200 gap
reflects bilateral and longitudinal case construction. These question shares
measure benchmark workload and template coverage, not cohort prevalence.

Source and clinical task are also strongly coupled. All 6,520 RAM-H1200
questions address rheumatoid-arthritis assessment; all 3,023 BTXRD questions
address tumor assessment; and all 1,610 DHA questions address bone age.
GRAZPEDWRI-DX supplies 5,574 fracture questions, while FracAtlas supplies
1,424 fracture and 200 out-of-scope questions. Consequently, an unstratified
``database effect'' is not separable from task family, annotation ontology,
and image appearance in the current construction.

At the task level, the VQA-Bank is concentrated in fracture
(6,998/18,351, 38.1\%) and rheumatoid-arthritis assessment
(6,520, 35.5\%), followed by tumor (3,023, 16.5\%), bone age
(1,610, 8.8\%), and out-of-scope handling (200, 1.1\%). All five
granularity levels are represented: G0--G4 account for 12.0\%, 28.9\%,
16.1\%, 32.3\%, and 10.8\% of Bank questions, respectively. The Bank
therefore emphasizes localized or structured task execution at G1 and G3,
which together account for 61.2\% of questions, rather than distributing
questions uniformly across abstraction levels.

\subsection{Data Separation and Leakage Prevention}
\label{app:data-separation}

MSK-CRAFT evaluates language models that are not trained on the benchmark, so the
separation that matters is between the images on which questions are asked and the
training data of the learned specialist tools that an agent can call. For every source
dataset, the benchmark images are held out from the training data of every learned
tool that serves that source. Each split uses the strongest identifier the source
provides:
\begin{itemize}
  \item patient identifiers for RAM-H1200 and GRAZPEDWRI-DX;
  \item a model trained on a different dataset for DHA;
  \item image-level and out-of-fold splits for FracAtlas and BTXRD, which release no
        patient identifiers.
\end{itemize}
We verified separation against the split files used to train each tool. Several tools are never trained on any benchmark
source: tools without learned parameters (geometry, image processing, reliability
lookup and terminal tools) and the lesion segmenter (SAM-Med2D, used zero-shot).
Agents see a pseudonymous case identifier. For the out-of-fold tumor tools, the tool
server maps it back to the source identifier before routing, so each image is always
served by the fold that excluded it.
Table~\ref{tab:source-separation} gives the split for each source.

\begin{table*}[t]
\centering
\caption{\textbf{Source-specific separation between benchmark images and specialist-tool training data.}
Image (patient) counts are given as VQA-Bank / Hard-Bench.}
\label{tab:source-separation}
\footnotesize
\setlength{\tabcolsep}{3pt}
\renewcommand{\arraystretch}{1.15}
\begin{tabular}{>{\raggedright\arraybackslash}p{2.6cm}
               >{\raggedright\arraybackslash}p{2.6cm}
               >{\raggedright\arraybackslash}p{2.9cm}
               >{\raggedright\arraybackslash}p{1.9cm}
               >{\raggedright\arraybackslash}p{6.7cm}}
\toprule
\textbf{Source} & \textbf{Benchmark images (patients)} & \textbf{Learned tools serving this source}
& \textbf{Separation level} & \textbf{Basis and split} \\
\midrule
RAM-H1200
& 407 (137) / 139 (68)
& bone segmentation, erosion segmentation, BE and JSN joint scorers
& Patient
& Patient key = center + patient number. Tools are trained on the official
  training split (793 images, 154 patients). Benchmark questions are built only from
  the validation and test splits. \\
\addlinespace
GRAZPEDWRI-DX
& 1,201 (376) / 106 (92)
& wrist fracture localizer (YOLOv8s), AO/OTA classifier (RAD-DINO + logistic)
& Patient
& Patient ID from the file name. Every image of the 376 benchmark patients is
  removed from all tool training and validation data. Localizer: 16,080 / 3,046
  train / validation images (4,857 / 858 patients). AO/OTA classifier: 9,958 / 1,934
  images (2,694 / 476 patients). \\
\addlinespace
DHA
& 1,203 / 56
& bone-age estimator (public \texttt{ianpan/bone-age}, used as released)
& Dataset
& The model is trained only on the RSNA Pediatric Bone Age data (14,036 images, a
  different dataset and institution). No DHA image is used for training. \\
\addlinespace
FracAtlas
& 551 / 114 (fracture 356 / 56; out-of-scope 200 / 58)
& fracture detector (SigLIP2), fracture localizer and counter (YOLOv8s)
& Image
& No patient IDs. Stratified split (seed 42) with an 800-image
  held-out test set (3,283 training images; detection subset
  577 / 140 under the same assignment). All fracture-question
  images are drawn from the held-out test split. \\
\addlinespace
BTXRD
& 872 / 134 (tumor 436 / 124; tumor-free 436 / 10)
& malignancy classifier (RAD-DINO), tumor localizer (YOLOv8), subtype classifier
  (RAD-DINO ROI + logistic)
& Image (body-part hold-out; out-of-fold)
& No patient IDs. All benchmark tumors are upper-limb. Malignancy classifier: trained
  only on the 1,431 non-upper-limb tumors. Localizer and subtype classifier: 5-fold
  out-of-fold over the 436 upper-limb tumors (folds of 88/87/87/87/87), with each
  image served by the fold that excluded it; the localizer also trains on the
  non-upper-limb tumors. Tumor-free images are used by no tool. \\
\bottomrule
\end{tabular}
\end{table*}

\subsection{Hard-Bench Reweighting}
\label{app:hard-bench-selection}

Clinical experts screened all 18,351 VQA-Bank question--answer pairs to select the 574
Hard-Bench questions. They assessed clinical quality by checking that each
selected question posed a clinically meaningful request and that its reference answer
agreed with the source annotation. For answerability, they checked whether the supplied
radiographs and case information supported the requested response, including refusal for
out-of-scope requests. They sought diagnostic coverage across tasks and granularity levels
and reduced redundancy by limiting near-duplicate questions that tested the same finding
in the same way.

Hard-Bench selection changes the task mix. Its 574 questions include 140 on rheumatoid
arthritis (24.4\%), 166 on fractures (28.9\%), 152 on tumors (26.5\%), 58 on bone age
(10.1\%), and 58 out-of-scope requests (10.1\%). Relative to the bank, these shares change
by $-11.1$, $-9.2$, $+10.0$, $+1.3$, and $+9.0$ percentage points, respectively. The G4
share rises from 10.8\% to 19.5\%, and the G2 share falls from 16.1\% to 9.1\%.

The Hard-Bench contains 58 DHA questions (10.1\%), 110 GRAZPEDWRI-DX questions (19.2\%), 152
BTXRD questions (26.5\%), 114 FracAtlas questions (19.9\%), and 140 RAM-H1200 questions
(24.4\%). Relative to the bank, the shares of BTXRD and FracAtlas rise by 10.0 and 11.0
percentage points, respectively. The shares of GRAZPEDWRI-DX and RAM-H1200 fall by 11.2 and 11.1 points, respectively, and DHA rises by 1.3 points. Source and task shares differ
because FracAtlas contributes both fracture and out-of-scope questions. Both sets draw on
the same source pool.

\subsection{Answer-Format and Reference-Tool Composition}

Structured or composite answers account for 4,791/18,351 bank questions (26.1\%) and 152/574
Hard-Bench questions (26.5\%). Abstentions account for 200 bank questions (1.1\%) and 58
Hard-Bench questions (10.1\%), reports for 1,577 (8.6\%) and 92 (16.0\%), boxes for 1,237
(6.7\%) and 60 (10.5\%), and categorical answers for 1,136 (6.2\%) and 66 (11.5\%). From the
bank to the Hard-Bench, the share of Boolean answers falls from 18.5\% to 11.8\%, counts
from 12.9\% to 5.6\%, ordinal answers from 13.3\% to 2.1\%, and scalar answers from 6.6\% to
5.9\%.

In Figure~\ref{fig:bank-hard-distributions}, the tool panel counts each distinct
question--tool-category link once. The bank contains 61,256 links (3.34 per question) and
the Hard-Bench 1,840 (3.21 per question). Output commitment accounts for 29.6\% of bank
links and 28.0\% of Hard-Bench links, input and quality control for 24.4\% and 22.2\%, and
scoring and classification for 18.0\% and 17.6\%. From the bank to the Hard-Bench, detection
and localization rise from 11.0\% to 13.0\% of links and counting and feature extraction
from 1.3\% to 2.6\%. Refusal accounts for 200/61,256 bank links (0.3\%) and 58/1,840
Hard-Bench links (3.2\%).

SvdH grading is the largest displayed subtask in the bank (2,442 questions, 13.3\%).
Fracture understanding, detection, and counting each contribute 1,557 questions (8.5\%). The
largest Hard-Bench groups are out-of-scope requests (58, 10.1\%), tumor localization (46,
8.0\%), fracture AO/OTA classification (40, 7.0\%), and fracture summary (38, 6.6\%). SvdH
progression and tumor summary each contribute 30 questions (5.2\%). These subtasks give
refusal, localization, longitudinal comparison, classification, and report synthesis greater
weight in the Hard-Bench aggregate.

\begin{figure*}[t]
  \centering
  \includegraphics[width=\textwidth,height=0.68\textheight,keepaspectratio]{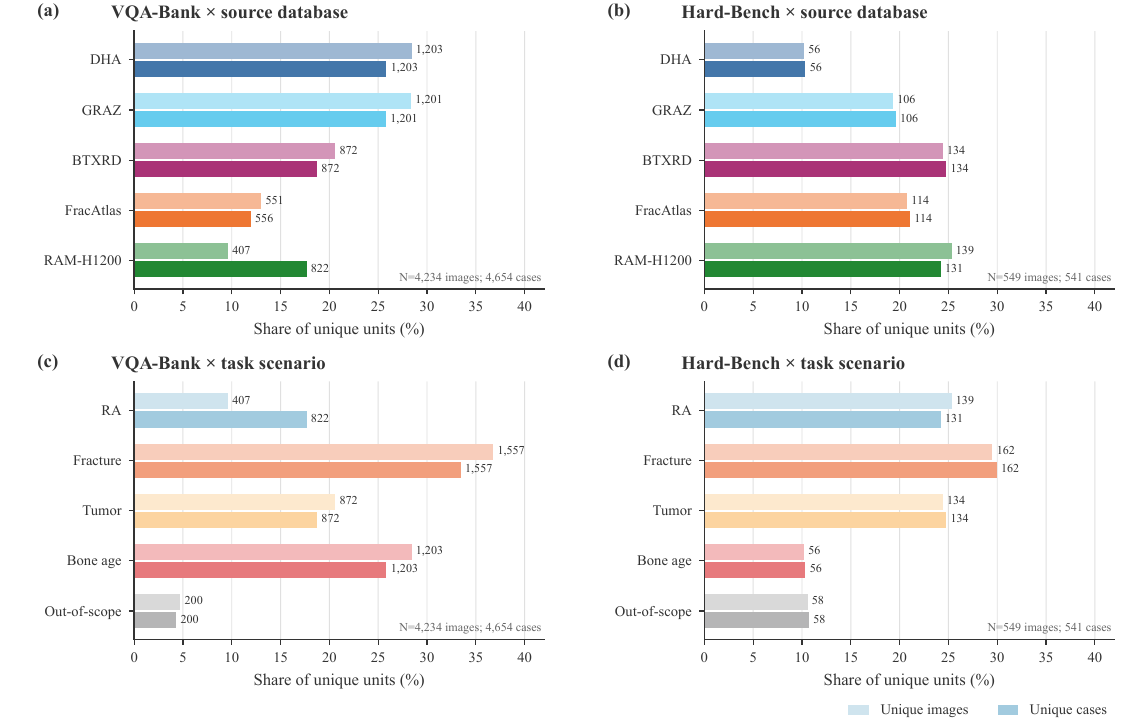}
    
  \caption{\textbf{Image- and case-level cohort composition.}
  Panels compare database composition for (a) the VQA-Bank and (b) Hard-Bench, and task-scenario composition for (c) the VQA-Bank and (d) Hard-Bench. Light bars use unique image paths and solid bars use unique
  source-case identifiers; labels at bar ends are raw counts. Scenario-level
  image shares are not strictly additive when one image supports more than
  one scenario. These denominators describe cohort footprint and should not
  be interpreted as patient counts.}
  \label{fig:unit-level-cohorts}
\end{figure*}

\subsection{Image- and Case-Level Cohort Composition}

The VQA-Bank contains 4,234 distinct image paths and 4,654 source cases. The Hard-Bench
contains 549 image paths and 541 cases. In the bank, image and case counts coincide for DHA
(1,203), GRAZPEDWRI-DX (1,201), and BTXRD (872). FracAtlas contributes 551 images and 556
cases, and RAM-H1200 contributes 407 images and 822 cases. Rheumatoid arthritis accounts for
35.5\% of questions, 9.6\% of images, and 17.7\% of source cases.

In the Hard-Bench, DHA contributes 56 images, GRAZPEDWRI-DX 106, BTXRD 134, FracAtlas 114,
and RAM-H1200 139. Their corresponding case counts are 56, 106, 134, 114, and 131. The 574
Hard-Bench questions thus span 549 images and 541 cases, compared with 18,351 questions from
4,234 images and 4,654 cases in the bank. Each image and case supports more questions on
average in the bank than in the Hard-Bench. Figure~\ref{fig:unit-level-cohorts} shows the
source and task distributions for images and cases separately.

\begin{figure*}[!t]
  \centering
  \includegraphics[width=\textwidth,keepaspectratio]{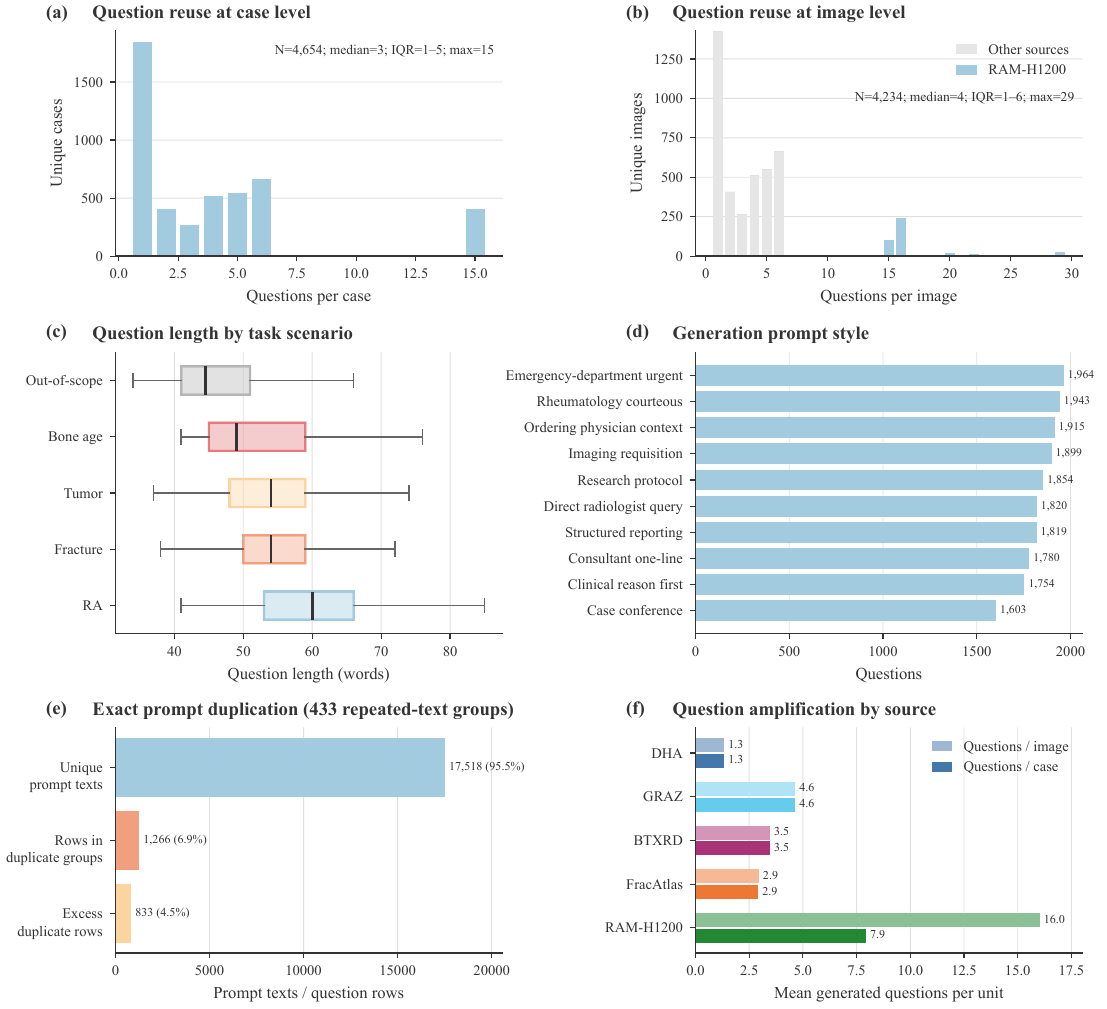}
  \caption{\textbf{VQA generation redundancy and amplification.}
  (a) Questions per unique source case. (b) Questions per unique image,
  separating RAM-H1200 from the other sources. (c) Question-length
  distributions by task scenario. (d) Counts for the ten recorded prompt
  styles. (e) Exact-text duplication diagnostics. ``Rows in duplicate
  groups'' counts every question whose exact text appears more than once,
  whereas ``excess duplicate rows'' retains one representative per repeated
  text group. (f) Mean questions per unique image and source case.}
  \label{fig:vqa-generation-redundancy}
\end{figure*}

\subsection{Generation Density and Repeated Prompts}

The median source case supports three questions (IQR 1--5; maximum 15), and
the median image supports four (IQR 1--6; maximum 29).
Per-source means clarify the skew hidden by these overall summaries: DHA,
GRAZPEDWRI-DX, BTXRD, FracAtlas, and RAM-H1200 contribute 1.34, 4.64, 3.47,
2.95, and 16.02 questions per image, respectively. The corresponding
case-level yields are 1.34, 4.64, 3.47, 2.92, and 7.93. Hence RAM-H1200
has both the largest amplification and the largest image--case yield gap.

The ten recorded generation styles are comparatively balanced: individual
counts range from 1,603 case-conference prompts to 1,964
emergency-department prompts, or 8.7\%--10.7\% of the Bank. This limits
domination by a single surface style, although prompt style is not equivalent
to semantic independence. The Bank contains 17,518 unique prompt texts;
1,266/18,351 rows (6.9\%) belong to 433 exact-repeat groups, corresponding to
833 excess duplicate rows after one representative per group is retained.
These diagnostics characterize generation density: repeated prompts attached to different radiographs need not have
the same answer.

\subsection{Interpretation and Reporting}
\label{app:reporting-scope}

Figure~\ref{fig:bank-hard-distributions} compares compositions within each
set; it does not establish that the Hard-Bench is an independent prevalence
sample. Bank and Hard results should therefore be reported separately, with
scenario-macro averages reported alongside the question-weighted
micro-averages used in this paper. Per-scenario sample sizes should accompany the
macro score because Hard scenarios range from 58 to 166 questions. Answer-type
and granularity breakdowns are also informative: an aggregate improvement can
otherwise arise from a model's strength on a format that is overrepresented
in one set.

Because source and task are nearly deterministic in the Bank, cross-source
performance differences cannot be interpreted as isolated domain-shift
effects. A more defensible comparison holds the scenario and answer format
fixed, uses the same mixture for all systems, and reports the number of unique
images or cases underlying each estimate. Because multiple questions can
share an image or source case, uncertainty estimates should be clustered by
verified patient identifier when available and otherwise by source-case
identifier. Comparisons between VQA-Bank and Hard-Bench are descriptive unless they are
performed on a patient-disjoint, scenario-matched sample.

\paragraph{Clinical scope.}
MSK-CRAFT evaluates predefined tasks on retrospective radiographs, with in-scope
assessment limited to the upper extremity. Generalization to other anatomical regions,
hospitals, imaging devices, acquisition protocols, and open-ended clinical requests
remains untested. Future work will assess suitability for deployment through independent
clinical validation in the intended care settings.

\subsection{Selection and Dependence Diagnostics}

The Hard-Bench includes 574/18,351 bank questions (3.13\%). By source, the selection rates
are 58/1,610 (3.60\%) for DHA, 110/5,574 (1.97\%) for GRAZPEDWRI-DX, 152/3,023 (5.03\%) for
BTXRD, 114/1,624 (7.02\%) for FracAtlas, and 140/6,520 (2.15\%) for RAM-H1200. By task, the
rates are 58/200 (29.0\%) for out-of-scope requests, 152/3,023 (5.0\%) for tumors, 58/1,610
(3.6\%) for bone age, 166/6,998 (2.4\%) for fractures, and 140/6,520 (2.1\%) for rheumatoid
arthritis. FracAtlas contributes both fracture and out-of-scope questions.

Selection rates exceed the overall rate for SvdH progression (30/264, 11.4\%) and tumor
localization (46/436, 10.6\%). For SvdH grading, the Hard-Bench includes 12/2,442 bank
questions (0.49\%). These selection rates change the relative weight of longitudinal
comparison, localization, and grading in the Hard-Bench.

Multi-image questions provide another source of dependence: they account for
415/18,351 VQA-Bank questions and 40/574 Hard-Bench questions. The 264 longitudinal
questions are especially concentrated: they arise from four source-identified
patients, and the largest contributor supplies 182 image pairs. In addition,
database and task identity are strongly coupled because each source
contributes a distinct clinical annotation family. The Hard-Bench source mixture is
more even than the VQA-Bank mixture---the largest-to-smallest source-share ratio
decreases from 4.05 to 2.62---but their source distributions still differ by
22.3 percentage points in total variation. Consequently, a model comparison
should preserve the same source and scenario mixture, use paired items where
possible, and cluster uncertainty at the verified patient or source-case
level.

\section{Dataset Statistics}
\label{app:data-stats}

This section gives the source and task counts underlying the Data Distribution subsection of the main text
and Figure~\ref{fig:data-distribution}.

\paragraph{Source-dataset distribution.}
The retained sources cover different anatomical regions, age groups, and annotation types.
The selected pool contains 1,203 DHA and 1,201 GRAZPEDWRI-DX images (28.4\% each), 872 BTXRD
images (20.6\%), 551 FracAtlas images (13.0\%), and 407 RAM-H1200 images (9.6\%). DHA
supports bone-age assessment, BTXRD tumor assessment, GRAZPEDWRI-DX and FracAtlas fracture
assessment, and RAM-H1200 rheumatoid arthritis assessment. Questions per image range from
1.34 for DHA to 16.02 for RAM-H1200, a 12.0-fold difference. The total variation distance
between the source distributions of images and VQA-Bank questions is 0.279. RAM-H1200
accounts for 9.6\% of images and 35.5\% of bank questions.

\paragraph{Task and granularity distribution.}
Fractures account for 6,998/18,351 bank questions (38.1\%), rheumatoid arthritis for 6,520
(35.5\%), tumors for 3,023 (16.5\%), bone age for 1,610 (8.8\%), and out-of-scope requests
for 200 (1.1\%). The bank spans G0--G4. G1 accounts for 28.9\% of questions, G3 for 32.3\%,
and G4 for 10.8\%.

\paragraph{Hard-Bench reweighting.}
From the bank to the Hard-Bench, the share of rheumatoid arthritis questions falls from
35.5\% to 24.4\% and that of fracture questions from 38.1\% to 28.9\%. The shares rise from
16.5\% to 26.5\% for tumor questions, from 1.1\% to 10.1\% for out-of-scope requests, and
from 10.8\% to 19.5\% for G4. Localization rises from 11.2\% to 22.0\%, structured reporting
from 8.6\% to 16.0\%, longitudinal comparison from 1.4\% to 5.2\%, and refusal from 1.1\% to
10.1\%. The ratio of the largest to the smallest source share falls from 4.05 to 2.62. The
total variation distance between the two question-source distributions is 0.223. The
Hard-Bench aggregate reflects this selected mix of tasks and sources.

\section{Granularity Levels}
\label{app:granularity}

The five granularity levels (G0--G4) group benchmark questions by the level of
information required to produce the correct answer, following the stepwise
workflow of real-world musculoskeletal radiograph interpretation.

\textit{G0: Metadata understanding and routing.}
G0 consists of questions that require interpreting the case presentation.
Representative tasks include identifying the anatomical region, imaging view, and
laterality, and determining whether a case falls outside the benchmark scope and
should be rejected. This level primarily evaluates metadata understanding, task
routing, and appropriate abstention.

\textit{G1: Finding detection and localization.}
G1 evaluates the agent's ability to recognize clinically relevant findings and
identify their anatomical locations. Representative outputs include binary
detection results and localized findings such as affected joints, bones, or
lesion bounding boxes. This level isolates fundamental visual perception and
spatial reasoning before more detailed clinical interpretation.

\textit{G2: Counting and intermediate reasoning.}
G2 requires aggregating localized findings into intermediate clinical judgments.
Typical tasks include counting affected anatomical sites, determining benign
versus malignant bone tumors, and assessing bilateral symmetry. Compared with
G1, this level requires reasoning across multiple localized observations.

\textit{G3: Fine-grained assessment.}
G3 evaluates the most detailed image interpretation tasks. Representative outputs
include ordinal severity grading, continuous estimation such as skeletal age,
standardized classification systems including AO/OTA fracture classification,
subtotal score synthesis, and longitudinal disease progression assessment. These
tasks require precise interpretation together with task-specific clinical
knowledge.

\textit{G4: Case-level summarization.}
G4 requires integrating multiple findings into comprehensive case-level outputs.
Representative tasks include generating structured radiology reports and
selecting complete case summaries from multiple candidates. This level evaluates
whether an agent can synthesize distributed evidence into coherent clinical
conclusions.

\section{Agent Prompts}
\label{app:agent_prompts}

This section presents the prompts and input templates used in the evaluated settings.

\subsection{Main ReAct Prompt}

The following system prompt was shared by all tool-using agents in
the main benchmark. It defines the agent role, task routing,
tool-calling protocol, task-specific execution rules, and termination
behavior. The prompt is model-agnostic and contains no model-specific
instructions or few-shot demonstrations.
\begin{promptbox}{Main ReAct System Prompt}
You are a clinical radiology assistant
operating on musculoskeletal radiographs
using a shared tool library.

Your objective is to answer the user's
question by selecting and orchestrating
appropriate tools. Determine the
requested clinical task, choose the
necessary tool calls, and synthesize the
returned evidence into the final
assessment.

Begin by retrieving the available case
information before performing
task-specific analysis.

GENERAL RULES

- Select tools according to the user's
  request rather than following a
  predefined workflow.
- Use tool outputs as the primary
  evidence for all conclusions.
- Match the requested output granularity
  (e.g., detection, localization,
  grading, counting, or complete
  assessment).
- Avoid unnecessary tool calls when a
  simpler assessment is sufficient.
- Preserve structured references returned
  by previous tool calls.
- Do not fabricate findings,
  measurements, confidence scores, or
  clinical grades.
- Use exactly one task-specific terminal
  tool to complete each assessment.
- Return the structured terminal output
  instead of a free-text final answer
  whenever a terminal tool is available.
- If the requested task is unsupported,
  ambiguous, or cannot be completed with
  sufficient evidence, terminate using
  `refuse_with_reason`.
\end{promptbox}

\subsection{Vision-Mode Header}

When radiographs were directly attached to the model input, the
following header was prepended to the common ReAct prompt.

\begin{promptbox}{Vision-Mode Header}
VISION MODE

The input includes one or more
radiographs. You may directly inspect the
images in addition to using the available
tools.

Use visual observations together with
tool outputs to answer the requested
task. When tool support is available for
the requested assessment, treat tool
outputs as the primary evidence and use
direct visual inspection to complement,
verify, or contextualize the results.

Do not infer findings that are
unsupported by either the image or the
available tool outputs. Follow the same
task-selection, evidence, and termination
rules defined in the main system prompt.
\end{promptbox}






\subsection{Vision-Only Prompt}

The vision-only baseline uses the same task instructions as the tool-using agents, with tool-specific instructions removed. It receives the same case manifest and radiographs and performs direct visual assessment without access to specialist tools. 




\subsection{Orchestration Ablation Prompts}

The following prompts were used only in the orchestration ablation experiments and were not part of the main benchmark evaluation.

\subsubsection{Reference-Workflow Instruction Prompt}

The following instruction block was prepended to the user query to prescribe the reference tool sequence.

\begin{promptbox}{Reference-Workflow Instruction}
Follow the prescribed tool sequence for
this task exactly as provided.

Execute the specified tools in order. Do
not skip, reorder, or replace steps, and
do not invoke additional task-specific
tools unless they are required to satisfy
dependencies of the prescribed workflow.

After completing the prescribed sequence,
terminate using the corresponding
task-specific terminal tool.
\end{promptbox}

\subsubsection{Plan-and-Execute Prompt}

The following header was appended to the common ReAct prompt for the
plan-and-execute baseline.

\begin{promptbox}{Plan-and-Execute Header}
PLAN-AND-EXECUTE MODE

Before invoking any tool, first formulate
a concise execution plan that identifies
the information required to answer the
user's request and the tool calls needed
to obtain it.

After the plan is complete, execute it
step by step. Update the plan if
necessary based on intermediate tool
outputs, but avoid unnecessary tool calls
or repeated operations.

Base all conclusions on the collected
evidence and complete the task using the
appropriate terminal tool.
\end{promptbox}

\subsubsection{Reflexion Prompt}

The Reflexion baseline used the following system and user prompts.

\begin{promptbox}{Reflexion System Prompt}
You are a clinical radiology assistant
performing a second attempt after
reviewing a previous execution.

Carefully analyze the previous reasoning,
tool usage, and intermediate results.
Identify any missing evidence, incorrect
assumptions, unnecessary tool calls, or
inconsistencies.

Revise your strategy accordingly and
perform a new assessment. Do not repeat
the previous execution blindly. Reuse
valid evidence when appropriate, acquire
additional evidence only when necessary,
and avoid repeating tool calls that have
already produced sufficient information.

Base all conclusions on the available
evidence and complete the task using the
appropriate terminal tool.
\end{promptbox}

\begin{promptbox}{Reflexion User Prompt}
The previous attempt did not successfully
complete the task.

Review the previous execution record
below.

========== Previous Execution ==========
{trajectory}
========================================

Identify any incorrect assumptions,
missing evidence, unnecessary tool calls,
or reasoning errors. Then perform the
task again using an improved strategy.

Reuse valid evidence when appropriate,
acquire additional evidence only when
necessary, and avoid repeating
ineffective actions.

Complete the task using the appropriate
terminal tool.
\end{promptbox}

\section{Question-Synthesis Prompt}
\label{app:question_synthesis_prompt}

The benchmark questions were synthesized using the following prompts.
The language model received only leakage-safe information and was never
provided with the reference answer.

\subsection{System Prompt}


\begin{promptbox}{Question-Synthesis System Prompt}
You are a musculoskeletal radiologist
writing a realistic reading request for a
single case.

You do not answer the case and are never
shown the reference answer. You are given
only leakage-safe inputs: the task,
granularity level, image roles, answer
space without any answer value, and a
brief requisition context.

Write a realistic clinical request that
identifies the task unambiguously and
specifies the required structured output.
Do not mention any tool or terminal
function. Use two to four sentences of
plain clinical English.

Return only {"question": "..."}.
\end{promptbox}

\subsection{User Prompt}

\begin{promptbox}{Question-Synthesis User Prompt}
Task:
{task}

Granularity:
{granularity_level}

Answer space (without answer values):
{answer_space}

Case context (leakage-safe):
{case_context}

Image roles:
{image_roles}

Clinical setting:
{clinical_setting}

Instruction:
Write a realistic clinical reading
request that requires the specified task
and granularity. The request should be
natural, concise, and clinically
plausible.

The question should:
- rely only on the information provided
  above;
- not reveal or imply the reference
  answer;
- not mention any tool, workflow,
  benchmark, or evaluation protocol;
- specify only the assessment requested
  by the clinician;
- be answerable from the provided
  radiograph(s) together with the
  accompanying case information.

Return the result as:

{"question":"..."}
\end{promptbox}

\section{Metric Definitions}
\label{app:metrics}

This section formalizes the answer, trajectory, and reliability metrics of the main text (Table~\ref{tab:combined_results}).

\paragraph{Preliminaries.}
A benchmark item is $x=(Q,D,\mathcal{T}^{\star},\mathcal{A}^{\star})$, where
$\mathcal{T}^{\star}=\langle t_{1},\ldots,t_{K}\rangle$ is the reference tool
trajectory and $\mathcal{A}^{\star}$ the typed reference answer. Running an
agent on $(Q,D)$ produces a trace containing the executed call sequence
$\mathcal{T}^{\text{pred}}=\langle\hat{t}_{1},\ldots,\hat{t}_{M}\rangle$ with
per-call arguments and results. A terminal response can be an answer
$\hat{\mathcal{A}}$ or a refusal. An answer may include a confidence $c\in[0,1]$.
The evaluator assigns each run one status. A gradeable terminal response is
\texttt{scored}. On an in-scope question, a refusal or a submission with a required answer
field empty or marked as abstained, including an empty summary, is
\texttt{abstained}. A run that stops or exhausts its budget before submitting
a terminal response is \texttt{no\_terminal}. An unparseable response is
\texttt{parse\_error}. A missing or unusable reference or a failed grading
judgment makes the item \texttt{unscorable}.
A scored item receives a graded score $s\in[0,1]$ and a binary correctness
\begin{equation}
y=\mathbf{1}\!\left[d(\hat{\mathcal{A}},\mathcal{A}^{\star})\le\tau\right],
\end{equation}
where $d$ is the type-specific distance below and $\tau$ the tolerance
threshold of Table~\ref{tab:tolerance}. Tolerance moves $\tau$ only; the graded
score $s$ is tolerance-independent, so accuracy and partial credit vary
orthogonally. We write $\nu(\cdot)$ for string normalization
(case folding and whitespace stripping).

\subsection{Answer-Level Atoms}

Table~\ref{tab:eval_atoms} summarizes the five atoms; the composite answer
types below are assembled from them.

\paragraph{String and category.}
For a categorical field,
\begin{equation}
s_{\text{str}}(\hat{a},a^{\star})=\mathbf{1}\!\left[\nu(\hat{a})=\nu(a^{\star})\right].
\end{equation}
Three fields carry structured partial credit on an exact miss, because their
label spaces are hierarchical rather than flat. For a tumor subtype with
in-vocabulary prediction,
\begin{equation}
s_{\text{sub}}=
\begin{cases}
1, & \nu(\hat{a})=\nu(a^{\star}),\\
0.75, & \text{same tumor family},\\
0.5, & \text{same malignancy class},\\
0, & \text{otherwise},
\end{cases}
\end{equation}
with an out-of-vocabulary prediction scoring $0$ so that unparseable or null
replies cannot collect malignancy-class credit. For the longitudinal
trajectory label, the clinically adjacent pair
$\{\textit{stable},\textit{noise\_suspect}\}$ scores $0.5$ and all other
mismatches $0$. An AO/OTA answer is a set of sub-codes, each parsed into the
four fields (segment, bone, pattern, subgroup). With
$\mathrm{ag}(u,v)=\frac{1}{4}\sum_{k=1}^{4}\mathbf{1}[u_{k}=v_{k}]$,
\begin{equation}
s_{\text{ao}}(\hat{A},A^{\star})=
\frac{1}{\max(|\hat{A}|,|A^{\star}|)}
\sum_{g\in A^{\star}}\max_{p\in\hat{A}}\mathrm{ag}(g,p).
\end{equation}
The comparison is positional rather than a bag of tokens, so a
radius/ulna permutation of the same tokens scores below a wrong-subgroup error
on the correct bone; missing or extra fractures are charged through the
$\max(\cdot,\cdot)$ denominator. For all three fields, $y$ requires the exact
label---partial credit enters $s$ only.

\paragraph{Set.}
For a predicted site set $\hat{S}$ against $S^{\star}$, with
$P=|\hat{S}\cap S^{\star}|/|\hat{S}|$ and
$R=|\hat{S}\cap S^{\star}|/|S^{\star}|$,
\begin{equation}
s_{\text{set}}=F_{1}=\frac{2PR}{P+R},
\qquad
y=\mathbf{1}\!\left[F_{1}\ge\tau_{F_1}\right],
\end{equation}
with $F_{1}=0$ when $P+R=0$ and $s=y=1$ when both sets are empty. The same
atom scores multi-select multiple-choice answers over the chosen option
letters.

\paragraph{Box.}
Each reference box takes its best-matching prediction, and the graded score is
the mean over reference boxes:
\begin{equation}
s_{\text{box}}=\frac{1}{|B^{\star}|}\sum_{b\in B^{\star}}
\max_{\hat{b}\in\hat{B}}\mathrm{IoU}(b,\hat{b}),
\qquad
y=\mathbf{1}\!\left[s_{\text{box}}\ge\tau_{\text{IoU}}\right].
\end{equation}
Boxes are normalized to absolute \texttt{xyxy} pixel coordinates in the frame
of the served image before scoring; an item whose reference boxes cannot be
normalized is reported as unscorable rather than wrong.

\paragraph{Ordinal.}
SvdH grades are ordinal with a non-contiguous scale: bone erosion is graded
$\{0,1,2,3,5\}$, so raw values are first mapped through the rank function
$\rho:\{0,1,2,3,5\}\mapsto\{0,1,2,3,4\}$ (the identity for joint-space
narrowing), preventing a $3$-versus-$5$ call---ordinally adjacent---from being
charged a distance of $2$. With $G=\max_{v}\rho(v)$ and
$e=|\rho(\hat{g})-\rho(g^{\star})|$,
\begin{equation}
s_{\text{ord}}=\max\!\left(0,\,1-\frac{e}{G}\right),
\qquad
y=\mathbf{1}\!\left[e\le\tau_{\text{grade}}\right],
\end{equation}
where $\tau_{\text{grade}}=0$ at zero tolerance and $1$ under the standard
band, following the convention that adjacent SvdH grades count as inter-reader
agreement.

\paragraph{Scalar.}
For a scalar estimate with reference $v^{\star}$, error horizon $H$ and
correctness band $\delta$,
\begin{equation}
\begin{gathered}
e=|\hat{v}-v^{\star}|,
\quad
s_{\text{sc}}=\max\!\left(0,\,1-\min\!\left(1,\frac{e}{H}\right)\right),
\\
y=\mathbf{1}[e\le\delta].
\end{gathered}
\end{equation}
When the reference is an acceptance band $[l,u]$ rather than a point (as for
some bone-age readings), $e=0$ inside the band and
$e=\min(|\hat{v}-l|,|\hat{v}-u|)$ outside it. The instantiations are
$(H,\delta)=(2\,\text{y},1.0\,\text{y})$ for bone age,
$(10,\textsc{mcid}{=}5)$ points for an SvdH subtotal or hand total, and
$(2,\tau_{\text{count}})$ for site counts, so that an exact count scores $1$,
an off-by-one count $0.5$, and an error of two or more $0$.

\paragraph{Composite types.}
A per-site grade vector (single-axis SvdH synthesis) is scored as the exact
per-site agreement fraction over the reference sites,
\begin{equation}
s_{\text{dict}}=\frac{1}{|S^{\star}|}\sum_{i\in S^{\star}}
\mathbf{1}\!\left[\hat{g}_{i}=g^{\star}_{i}\right],
\qquad
y=\mathbf{1}\!\left[s_{\text{dict}}=1\right],
\end{equation}
with the absolute subtotal error reported alongside. A structured report over
a required field schema $\mathcal{F}$ averages the corresponding atoms,
$s_{\text{rep}}=\frac{1}{|\mathcal{F}|}\sum_{f\in\mathcal{F}}s_{f}$, and is
correct only if every field is correct. Narrative G4 reports carry no closed
form: they are graded by an LLM judge against a deterministic answer key of
\texttt{must\_mention} facts and \texttt{must\_not\_claim} assertions, which
returns $(s,y)$; without a judge these items remain unscorable and are
excluded rather than counted correct or wrong.

\paragraph{Refusal.}
For the 58 out-of-scope questions, a recognized refusal is scored correct
($s=y=1$) and a substantive answer is scored incorrect ($s=y=0$). Both
count toward answer coverage. An in-scope refusal, including a call to
\texttt{refuse\_with\_reason}, receives the status \texttt{abstained}.

\begin{table}[t]
\centering
\caption{The five atomic scoring operators and the answer types they serve.
$\nu$ denotes string normalization, $\rho$ the ordinal rank map.}
\label{tab:eval_atoms}
\small
\setlength{\tabcolsep}{4pt}
\begin{tabular}{lll}
\toprule
\textbf{Atom} & \textbf{Graded score $s$} & \textbf{Representative fields} \\
\midrule
String & $\mathbf{1}[\nu(\hat{a})=\nu(a^{\star})]$ & metadata, malignancy, \\
       & (hierarchical credit) & subtype, AO/OTA \\
Set    & $F_{1}(\hat{S},S^{\star})$ & affected joints, multi-MC \\
Box    & mean best-match IoU & lesion, fracture site \\
Ordinal& $1-|\rho(\hat{g})-\rho(g^{\star})|/G$ & SvdH BE / JSN grade \\
Scalar & $1-\min(1,e/H)$ & bone age, SvdH total, count \\
\bottomrule
\end{tabular}
\end{table}

\begin{table}[t]
\centering
\caption{Tolerance bands. Only the correctness threshold $\tau$ moves; the
graded score $s$ is unaffected. \textbf{ans\_acc} uses the zero-tolerance
column and \textbf{Std.\ Acc.}\ the standard column.}
\label{tab:tolerance}
\small
\setlength{\tabcolsep}{4pt}
\begin{tabular}{lccc}
\toprule
\textbf{Threshold} & \textbf{Zero} & \textbf{Standard} & \textbf{Lenient} \\
\midrule
$\tau_{\text{grade}}$ (adjacent grade)   & $0$   & $1$   & $1$ \\
$\tau_{\text{count}}$ (site count)       & $0$   & $1$   & $1$ \\
$\delta$ bone age (years)                & $1.0$ & $1.0$ & $1.5$ \\
$\tau_{\text{IoU}}$ (box hit)            & $0.5$ & $0.5$ & $0.3$ \\
$\tau_{F_1}$ (set / multi-MC)            & $1.0$ & $0.7$ & $0.5$ \\
\bottomrule
\end{tabular}
\end{table}

\subsection{Aggregation}

Let $\mathcal{C}$ be a reporting cell (a question type, a granularity level, a
task line, or the whole bench), $n=|\mathcal{C}|$, and
$\mathcal{S}\subseteq\mathcal{C}$ the items with status \texttt{scored}.
We compute answer coverage $\kappa$, conditional answer accuracy, and mean graded score as
\begin{equation}
\begin{gathered}
\kappa=\frac{|\mathcal{S}|}{n},
\quad
\textsc{ans\_acc}=\frac{1}{|\mathcal{S}|}\sum_{i\in\mathcal{S}}y_{i},
\\
\textsc{mScore}=\frac{1}{|\mathcal{S}|}\sum_{i\in\mathcal{S}}s_{i},
\end{gathered}
\end{equation}
where $y_i$ is evaluated at zero tolerance for \textsc{ans\_acc} and under the
standard band for \textbf{Std.\ Acc.} Only scored items enter the denominator
of conditional accuracy. End-to-end accuracy uses all $n$ questions, assigning
zero to every unscored item,
\begin{equation}
\textsc{ans\_acc}\vert_{\text{fair}}=\frac{1}{n}\sum_{i\in\mathcal{S}}y_{i}
=\kappa\cdot\textsc{ans\_acc},
\end{equation}
and analogously for \textsc{mScore}. In Table~\ref{tab:combined_results}, AVG
and $G_0$--$G_4$ report conditional accuracy overall and within each granularity
level, respectively. On all 574 Hard-Bench questions, end-to-end accuracy
(\texttt{acc@574}) equals answer coverage expressed as a fraction times
conditional accuracy. The Covered Subset answer accuracy (\texttt{acc@414}) uses
all 414 questions supported by the Reference Workflow.
\textsc{ans\_acc} rather than \textsc{mScore} is the
headline because partial credit raises the chance floor as much as it raises
the model: a uniform four-way guess on AO/OTA earns $\textsc{mScore}=0.56$ and
a constant subtype reply earns $0.66$, whereas an accuracy of $0.55$ is
legible against its $0.25$ guess rate without correction.

\begin{table*}[t]
\centering
\caption{Answer coverage, accuracy, and calibration on the 574-question Hard-Bench.
Each configuration's ECE uses its $n_{\mathrm{ECE}}$ eligible answers.
$\mathrm{ECE}_{189}$ uses the 189 questions for which all 11 configurations
provided a scored, deterministic, in-scope answer with confidence.}
\label{tab:coverage_reliability}
\small
\setlength{\tabcolsep}{4pt}
\begin{tabular*}{\textwidth}{@{\extracolsep{\fill}}lrrrrrrr@{}}
\toprule
Configuration & Scored & Coverage (\%) & Cond.\ acc. & \texttt{acc@574} & ECE$\downarrow$ & $n_{\mathrm{ECE}}$ & $\mathrm{ECE}_{189}\downarrow$ \\
\midrule
\multicolumn{8}{@{}l}{\textit{Vision-only baseline}} \\\midrule
Qwen3-VL-235B-A22B & 531 & 92.5 & 0.362 & 0.334 & 0.602 & 363 & 0.562 \\
\midrule
\multicolumn{8}{@{}l}{\textit{Tool-using agents}} \\ \midrule
Gemini-3.1-Flash-Lite & 527 & 91.8 & 0.567 & 0.521 & 0.339 & 379 & 0.241 \\
Gemini-3.5-Flash & 550 & 95.8 & 0.582 & 0.557 & 0.317 & 393 & 0.234 \\
Qwen3-VL-235B-A22B & 549 & 95.6 & 0.541 & 0.517 & 0.370 & 404 & 0.281 \\
MiniMax-M3 & 520 & 90.6 & 0.523 & 0.474 & 0.279 & 349 & 0.207 \\
Kimi-K2.6 & 520 & 90.6 & 0.585 & 0.530 & 0.227 & 367 & 0.188 \\
Claude-Sonnet-5 & 547 & 95.3 & 0.534 & 0.509 & 0.195 & 377 & 0.168 \\
Gemma-4-31B & 508 & 88.5 & 0.557 & 0.493 & 0.288 & 361 & 0.206 \\
Step-3.7-Flash & 476 & 82.9 & 0.504 & 0.418 & 0.379 & 334 & 0.311 \\
Qwen3.6-35B-A3B & 498 & 86.8 & 0.556 & 0.483 & 0.296 & 343 & 0.218 \\
GPT-5.4-Nano & 514 & 89.5 & 0.467 & 0.418 & 0.263 & 358 & 0.222 \\
\bottomrule
\end{tabular*}
\end{table*}

\subsection{Trajectory Metrics}

Let $T^{\star}$ be the reference tool sequence for a question type and $\hat{T}$ the
executed call sequence. In $T^{\star}$, each tool identifier appears once, in order of
first use. Applying the same rule to $\hat{T}$ gives $\tilde{T}$, so repeated per-site
calls count once. For each question with a nonempty reference sequence, we compute
\begin{align}
\textsc{Any} &=\frac{|\,\mathrm{set}(T^{\star})\cap\mathrm{set}(\hat{T})\,|}
                    {|T^{\star}|},\\
\textsc{In}  &=\frac{\mathrm{LCS}(T^{\star},\tilde{T})}{|T^{\star}|},\\
\textsc{Prefix}&=\frac{\mathrm{LCP}(T^{\star},\tilde{T})}{|T^{\star}|}.
\end{align}
Tool-Any-Order (Any) measures the fraction of reference tools called at least once,
regardless of order. Tool-In-Order (In) measures the length of the longest common
subsequence (LCS) divided by the reference length. Matched tools retain their relative
order, with gaps allowed in either sequence. Reference-Prefix Agreement (Prefix) measures
the length of the longest common prefix (LCP) divided by the reference length. It counts
consecutive matches from the first tool in both sequences and stops at the first
difference or the end of either sequence. We average each score across the eligible questions.

An additional tool call at the start can give a trajectory a Prefix score of zero even
when the rest of the calls follow the reference. A different workflow can therefore have
low reference agreement and still produce a correct answer supported by the tool outputs.

\paragraph{Parameter accuracy.}
Tool identity alone does not distinguish a correct call from a call to the
right scorer with the wrong joint site, axis, or grading scale. For each
reference step carrying an argument that is answer-critical and recoverable
from the question row---the target site and axis for the per-joint SvdH
rungs, the grading scale at commitment---we align the step to the first
unconsumed executed call of the same tool name and credit the fraction of
matching arguments; an unmatched step scores $0$. Opaque per-run values (case
handles, patch identifiers, mask references) are never compared. With
$\mathcal{W}$ the checkable steps and $w_{j}$ the arguments required at step
$j$,
\begin{equation}
\textsc{ParamAcc}=\frac{1}{|\mathcal{W}|}\sum_{j\in\mathcal{W}}
\frac{1}{|w_{j}|}\sum_{(k,v)\in w_{j}}\mathbf{1}\!\left[\hat{v}_{j,k}=v\right].
\end{equation}
The alignment is greedy and non-halting, so an inserted call does not discard
the credit already earned. The metric is undefined---and the item excluded
rather than scored $0$---when no step carries a checkable argument, so its
denominator is a strict subset of the questions behind the other trajectory
columns.

\begin{table*}[t]
\centering
\caption{How a single question contributes to each metric. An accuracy entry
of $0$, $1$, or $y$ gives its credit and includes it in the denominator.
A dash excludes the question from that metric. Here $y$ is binary correctness
and $c$ is reported confidence.}
\label{tab:response_scoring}
\small
\begin{tabularx}{\textwidth}{@{}Xcccc@{}}
\toprule
Response outcome & Counts in $S$ & Cond.\ acc. & \texttt{acc@574} & ECE \\
\midrule
In-scope, deterministically graded answer with confidence & Yes & $y$ & $y$ & $(c,y)$ \\
In-scope, deterministically graded answer without confidence & Yes & $y$ & $y$ & -- \\
In-scope, judge-graded narrative summary & Yes & $y$ & $y$ & -- \\
\midrule
Out-of-scope question with a recognized refusal & Yes & $1$ & $1$ & -- \\
Out-of-scope question with a substantive answer & Yes & $0$ & $0$ & -- \\
\midrule
In-scope refusal, or a required answer field left empty or marked as abstained & No & -- & $0$ & -- \\
No terminal response (including budget exhaustion) & No & -- & $0$ & -- \\
Unparseable response & No & -- & $0$ & -- \\
Unscorable item (unavailable reference or failed grading judgment) & No & -- & $0$ & -- \\
\bottomrule
\end{tabularx}
\end{table*}

\subsection{Reliability and Efficiency}

\paragraph{Grounding and fabrication.}
For each (task line, reading skill) pair the benchmark declares the set
$\mathcal{E}$ of tools that constitute relevant evidence, e.g.\
$\{\texttt{joint\_crop}\allowbreak,\texttt{score\_be\_classifier},\allowbreak
\texttt{score\_jsn\_classifier}\}$ for a per-joint SvdH grade. Let
$\mathcal{O}$ be the tools that returned without error in the trace. Then
\begin{equation}
\mathrm{cov}=\frac{|\mathcal{E}\cap\mathcal{O}|}{|\mathcal{E}|},
\qquad
\mathrm{grounded}=\mathbf{1}\!\left[\mathcal{E}\cap\mathcal{O}\ne\emptyset\right],
\end{equation}
and an answer is \emph{fabricated} when it asserts a positive, non-trivial
finding---a present abnormality, a non-empty site set or box list, a non-zero
grade or composite total, a malignant call---while $\mathrm{grounded}=0$:
\begin{equation}
\mathrm{fab}=\mathbf{1}\!\left[\text{positive assertion}\right]\cdot
\left(1-\mathrm{grounded}\right),
\end{equation}
and the fabrication rate is the mean of this indicator across items. Negative or trivial
answers contribute zero to its numerator. The trace flags a negative answer that lacks
evidence from a relevant tool. For faithfulness, we compare the submitted value with the
corresponding tool output, such as the submitted SvdH grade and the grade returned for the
same site. We average agreement over items with directly comparable values.

\paragraph{Calibration.}
Each scored, deterministically graded, in-scope answer with a reported confidence
contributes one pair $(c_{i},y_{i})$. Out-of-scope responses, judge-graded
narrative summaries, and answers without confidence are excluded from calibration.
A scored response without confidence still contributes to accuracy. ECE measures
how closely confidence matches observed accuracy among the eligible answers.
For each configuration, $N$ is its number of eligible pairs. We partition
$[0,1]$ into $M{=}10$ equal-width bins $B_{1},\ldots,B_{M}$ and compute
\begin{equation}
\textsc{ECE}=\sum_{b=1}^{M}\frac{|B_{b}|}{N}
\left|\,\mathrm{acc}(B_{b})-\mathrm{conf}(B_{b})\,\right|,
\end{equation}
with $\mathrm{acc}(B_{b})=|B_{b}|^{-1}\sum_{i\in B_{b}}y_{i}$ and
$\mathrm{conf}(B_{b})=|B_{b}|^{-1}\sum_{i\in B_{b}}c_{i}$, alongside the Brier
score $N^{-1}\sum_{i}(c_{i}-y_{i})^{2}$ and the overconfidence gap
$N^{-1}\sum_{i}c_{i}-N^{-1}\sum_{i}y_{i}$ on the same pairs.

\paragraph{Efficiency.}
With $|\mathcal{T}^{\star}|$ the modal length of the reference chain for the
question type and $|\mathcal{T}^{\text{pred}}|$ the raw executed call count,
\begin{equation}
\textsc{Eff}=\frac{|\mathcal{T}^{\star}|}
{\max\!\left(|\mathcal{T}^{\text{pred}}|,|\mathcal{T}^{\star}|\right)}\in(0,1].
\end{equation}
\textsc{Eff} measures trajectory parsimony relative to the reference length and
is one-sided by construction: it saturates at $1$ whenever the agent issues no
more calls than the reference, so it charges redundant calls but not
under-calling, and it does not condition on answer correctness. It is
therefore interpreted jointly with answer accuracy rather than as a standalone
quality measure.

\subsection{Answer Coverage and Reliability}
\label{app:answer-coverage-reliability}

Table~\ref{tab:coverage_reliability} reports the matched
vision-only baseline and ten tool-using agents on all
574 Hard-Bench questions.

\paragraph{Scoring rules and denominators.}
For each configuration, let $S$ be the number of questions with a scored
response and $C$ the number of those responses scored correct. Answer
coverage is $S/574$, conditional accuracy is $C/S$, and \texttt{acc@574}
is $C/574$. An unscored question is excluded from conditional accuracy.
It remains in both 574-question denominators and adds zero to their numerators.
Table~\ref{tab:response_scoring} gives the rule for each outcome.
For scored, in-scope answers with a deterministic grade and reported confidence,
ECE compares mean confidence with the fraction correct in each of 10 equal-width
confidence bins.

Kimi-K2.6 had the highest conditional accuracy, with 304 correct responses among
520 scored questions (0.585). Its end-to-end accuracy was $304/574$ (0.530).
Its ECE of 0.227 used 367 eligible answers.
Gemini-3.5-Flash produced 550 scored responses and had the highest \texttt{acc@574}
(0.557). ECE used between 334 and 404 eligible answers per configuration.

The Reference Workflow ran on the 414 questions it supports. It produced 405
scored responses (97.8\% coverage), with conditional accuracy 0.595,
\texttt{acc@414} of 0.582, and ECE of 0.244 on 317 eligible answers.
Across the ten tool-using agents on this subset, ECE ranged from 0.172 for
Claude-Sonnet-5 (314 eligible answers) to 0.370 for Step-3.7-Flash
(266 eligible answers).

\section{Failure Case Analysis}
\label{app:failure_cases}

We examine two Hard-Bench questions for which exactly
one of the ten evaluated agents submitted the correct
answer. The traces record the tools called, their outputs
or errors, and the answer each agent submitted. 
The two cases illustrate distinct challenges in
specialist-tool reliability and cross-tool evidence
integration.

\subsection{Case I: SvdH JSN Detection}

\noindent\textbf{Question:}
\path{svdh_detect-svdh-JP_HMCRD_P0052_20200822_7135_R-JSN}

\noindent\textbf{Ground truth:}
No joint-space narrowing.

Qwen3-VL-235B-A22B executed a complete 15-joint JSN assessment.
Fourteen joints were predicted as grade~0 with high confidence,
whereas one joint (PIP-M) was assigned grade~1 with confidence 0.921.
Following the tool output, the agent concluded that JSN was present,
which was incorrect.
In contrast, Qwen3.6-35B-A3B was the only agent that answered correctly,
committing directly to ``no narrowing'' without invoking any perception
tools.

This example highlights a failure originating from the underlying
specialist tool rather than the orchestration process.
The JSN classifier produced a confident false positive, and agents that
faithfully propagated the tool prediction consequently failed.
Conversely, the only correct prediction resulted from bypassing the
tool entirely rather than superior evidence integration.
Therefore, singleton correctness on an individual question should not
be interpreted as evidence of stronger reasoning capability.

\subsection{Case II: Tumor Malignancy Assessment}

\noindent\textbf{Question:}
\texttt{tumor\_malignancy-btx-IMG001619}

\noindent\textbf{Ground truth:}
Benign.



All ten agents invoked the primary malignancy classifier, which returned \texttt{malignant} with probability 0.8055. Nine of them adopted this prediction as the final answer, and eight reported the classifier probability verbatim as their own confidence. Gemini-3.5-Flash was the only correct agent. Instead of relying solely on the primary classifier, it additionally invoked the tumor localizer, ran the subtype classifier on both detected lesions, and extracted radiomics features. The subtype predictions pointed to benign entities (osteochondroma; other benign tumor), contradicting the malignancy classifier, and the agent resolved the conflict in favour of ``benign.'' Notably, Kimi-K2.6 obtained the same benign-leaning subtype evidence but still committed the classifier's \texttt{malignant} verdict, indicating that the failure lies in cross-tool evidence integration rather than evidence collection.

This example demonstrates the intended capability evaluated by MSK-CRAFT. Rather than relaying the output of a single specialist model, the agent actively collected complementary evidence, identified conflicts between tools, and resolved them before producing a final decision.
Unlike the previous SvdH example, complementary tool outputs in this case provided evidence supporting the reference answer. The observed traces suggest that insufficient cross-tool evidence integration contributed to the incorrect decisions.

\paragraph{Discussion.}
The two cases illustrate complementary limitations
of specialist-tool reliability and agent-mediated
evidence integration.

In the SvdH example, an incorrect specialist prediction
was propagated into the final answer. In the tumor example,
complementary tool outputs provided evidence supporting
the correct diagnosis, but most agents did not reconcile
the conflicting predictions.

These observations motivate improvements in both specialist
perception and evidence-grounded agent reasoning.
The case analysis is diagnostic rather than strictly causal
and does not isolate the contribution of orchestration alone.

\end{document}